\documentclass{article}
\usepackage{microtype,graphicx,booktabs}
\usepackage[hyperfootnotes=false]{hyperref}

\usepackage[preprint]{icml2027}
\usepackage{amsmath,amssymb,amsthm,xcolor}
\newtheorem{proposition}{Proposition}
\hypersetup{
  pdfauthor={Xizhe Zhang, Fan Shi, Mianzhao Wang, Jiangpeng Zheng, Xu Cheng, Shengyong Chen},
  pdftitle={Baseline Selection and Scoring Rules Affect Measured Gains in Spatial Crop Evaluation}
}

\icmltitlerunning{Baselines and Scoring Rules in Spatial Crop Evaluation}

\begin{document}

\twocolumn[
\icmltitle{Baseline Selection and Scoring Rules Affect Measured Gains\texorpdfstring{\\}{}
in Spatial Crop Evaluation}

\makeatletter
\newcounter{@affilinst1}\setcounter{@affilinst1}{1}
\newcounter{@affilinst2}\setcounter{@affilinst2}{2}
\newcounter{@affilinst3}\setcounter{@affilinst3}{3}
\setcounter{@affiliationcounter}{3}
\makeatother
\icmlsetsymbol{corr}{*}

\begin{icmlauthorlist}
\icmlauthor{Xizhe Zhang}{inst3}
\icmlauthor{Fan Shi}{inst1,inst2,inst3,corr}
\icmlauthor{Mianzhao Wang}{inst1,inst2}
\icmlauthor{Jiangpeng Zheng}{inst3}
\icmlauthor{Xu Cheng}{inst3}
\icmlauthor{Shengyong Chen}{inst1,inst2,inst3}
\end{icmlauthorlist}

\icmlaffiliation{inst1}{Engineering Research Center of Learning-Based Intelligent System, Ministry of Education, Tianjin University of Technology, 391 Binshui West Road, Xiqing District, Tianjin 300384, China}
\icmlaffiliation{inst2}{Key Laboratory of Computer Vision and System, Ministry of Education, Tianjin University of Technology, 391 Binshui West Road, Xiqing District, Tianjin 300384, China}
\icmlaffiliation{inst3}{School of Computer Science and Engineering, Tianjin University of Technology, 391 Binshui West Road, Xiqing District, Tianjin 300384, China}
\icmlcorrespondingauthor{Fan Shi}{shifan@email.tjut.edu.cn}
\icmlkeywords{vision-language models, spatial reasoning, evaluation audit, visual cropping, multiple-choice scoring}

\vskip 0.15in
]

\printAffiliationsAndNotice{}

\begin{abstract}
A visual crop can raise multiple-choice accuracy substantially while yielding a much smaller gain in exact directional accuracy, and even its sign can shift when the baseline changes. On 996 ViewSpatial-Bench camera-orientation items (exploratory), cropping gave Qwen2.5-VL-7B-Instruct 49 more multiple-choice hits than a marked full-image retry yet only 11 more exact direction matches; across all 1,838 two-task items, it achieved a net gain of 61 answers over retrying with no clear advantage over keeping its initial answer. We audit how baselines and scoring rules shape measured crop gains across full 1,838-item panels for Qwen3.5-Flash and Qwen2.5-VL-7B-Instruct and 567 paired second-pass items for DeepSeek-V4.1-Flash, forking one option-free first pass into parallel retry and crop arms. Holding predicted directions fixed, we derive a closed-form contrast for excluding adjacent distractors. On a shared 208-item panel selected using historical DeepSeek outcomes and answer choices, DeepSeek and Qwen2.5-VL-7B tied on exact retry accuracy (26 matches each), yet excluding adjacent distractors compressed DeepSeek's gain, amplified 7B's exploratory gain, and left the contrast near zero for Qwen3.5-Flash, while tie order, parser fallbacks, and coordinate interpretation further shifted conclusions. These findings motivate reporting gains over the initial answer alongside angular errors and distractor, tie-breaking, and validity audits.

\end{abstract}

\section{Introduction}
\label{sec:intro}

Consider a vision--language model that places a person one direction away from the true orientation. A closer look may correct that near miss without raising the multiple-choice score if the original options already rewarded it, or turn a coarse error into a near miss that earns credit without hitting the exact direction. When a visual crop improves a spatial multiple-choice score, how much reflects a better direction estimate rather than a change in baseline or scoring rule?

\begin{figure*}[t]
\centering
\includegraphics[width=0.90\textwidth]{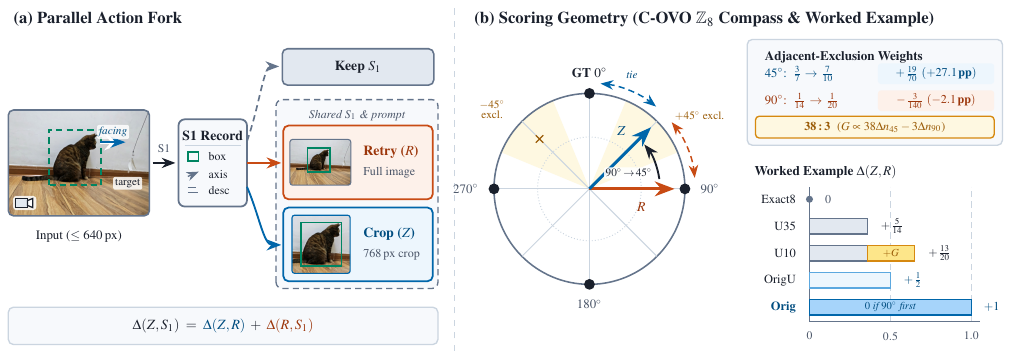}
\vspace{-5pt}
\caption{Controlled evaluation protocol and scoring geometry (illustrative scene in~(a)). (a) One structured, option-free Stage-1 pass ($S_1$) forks from the identical record into keeping $S_1$, a marked full-image retry ($R$), or a marked 768\,px anchor crop ($Z$) under the identical Stage-2 prompt, satisfying $\Delta(Z,S_1)=\Delta(Z,R)+\Delta(R,S_1)$. (b) On \texttt{C-OVO} ($\mathbb{Z}_8$), excluding $\pm 45^\circ$ distractors lifts $45^\circ$ credit from $3/7$ (\texttt{U35}) to $7/10$ (\texttt{U10}, $+27.14$\,pp) and lowers $90^\circ$ credit from $1/14$ to $1/20$ ($-2.14$\,pp, $38:3$ ratio). The worked example ($g=0^\circ$, $R=90^\circ$, $Z=45^\circ$, options $(0^\circ,90^\circ,180^\circ,270^\circ)$) contrasts \texttt{Exact8}, \texttt{U35}, \texttt{U10} ($+G$), \texttt{OrigU}, and option-order-dependent \texttt{Orig}.}
\label{fig:overview}
\vspace{-8pt}
\end{figure*}

Evaluating visual cropping requires separating two decisions. Crop-versus-retry holds the Stage-2 prompt, schema, and shared first-pass record fixed to measure the composite visual-input shift (cropping, resampling, context removal, and marking), whereas crop-versus-first-pass asks whether the extra step beats keeping the initial answer. We audit both across two ViewSpatial-Bench tasks, spanning full 1,838-item panels for Qwen3.5-Flash and Qwen2.5-VL-7B-Instruct and 567 paired items for DeepSeek-V4.1-Flash, by forking one structured, option-free first pass ($S_1$) into a parallel marked full-image retry ($R$) and marked anchor crop ($Z$) from the same record (Figure~\ref{fig:overview}a). Across the full panel (Figure~\ref{fig:comparator}a, exploratory), baselines diverge oppositely: 7B gains $+3.32$\,pp over $R$ yet shows no clear gain over $S_1$ ($-0.49$\,pp), whereas Flash improves in both follow-up views and depends strongly on fallback and parsing choices. On 7B's 996 camera-perspective orientation (\texttt{C-OVO}) items (Figure~\ref{fig:comparator}b), cropping adds 49 original multiple-choice hits over $R$ versus 11 exact matches as circular error drops $5.51^\circ$, while swapping the baseline to $S_1$ reverses all three point estimates (Section~\ref{sec:comp_bridge}).

On a fixed 368-item panel (\texttt{Sel368}) selected by a rule trained on historical DeepSeek outcomes using candidate-based margin, DeepSeek beats retries, whereas neither Qwen replication clears its two-endpoint Holm threshold at $\alpha = 0.05$ (Table~\ref{tab:fixed}). Full-panel comparisons, policy replays, and 7B's scoring anchor results remain exploratory.

Building on controls for RL tool use \citep{ma2026}, second-look compaction \citep{andrews2026}, KV-cache re-looking \citep{do2026}, choice bias \citep{zeno2025,maSpatialLexical2026}, and multiple-choice grading \citep{balepurScoreboard2026,hasan2026}, we contribute:
\begin{enumerate}
\item \textbf{Comparator sensitivity (Section~\ref{sec:comparator}).} We show how $Z-R$ and $Z-S_1$ diverge when Stage~2 helps or hurts $S_1$, even with 100\% strict JSON and zero re-requests on 7B, and quantify Flash fallback and parser sensitivity.
\item \textbf{Bidirectional scoring sensitivity (Section~\ref{sec:scoring}).} We audit all 996 \texttt{C-OVO} items, derive an exact closed-form contrast for excluding $\pm 45^\circ$ distractors, decompose \texttt{Orig} versus \texttt{Exact8}, and show on 208 shared items that despite tied exact retry accuracy (26 hits each), the same rule compresses DeepSeek's gain ($-2.16$\,pp), amplifies 7B's exploratory gain ($+3.44$\,pp), and leaves Flash near zero.
\item \textbf{Reproducible evaluation audit (Section~\ref{sec:checks}).} We document a processor-grid coordinate mismatch in our open-weight evaluation pipeline, degenerate geometry inside valid JSON, and parser-driven significance shifts, with a five-point checklist and anonymized verification archive.
\end{enumerate}

\section{Related Work}
\label{sec:related}

\paragraph{Visual tool use and second-look audits.}
Active region selection spans guided visual search \citep{wu2024vstar}, training-free attention cropping \citep{zhang2025vicrop}, and RL-trained crop policies \citep{zheng2025deepeyes,lin2026}. To audit what cropping adds beyond language reasoning, \citet{ma2026} separate tool-induced from intrinsic RL gains via disabled-execution controls. Closer to our training-free setting, \citet{andrews2026} replay frozen model histories across full, shifted, blacked-out, and tiled views, showing that spatial compaction drives most gains and tracing Qwen3.8's \texttt{full} $<$ \texttt{direct} drop to 75 further crop requests scored incorrect plus an ${\approx}0.67\times$ downscaled duplicate full image. \citet{do2026} evaluate question-conditioned KV-cache zooming with stability, cost, and primary--exploratory controls, while SEER hides candidate relations during localization and combines local views, scene context, and box geometry \citep{liuSeer2026}. Where \citet{andrews2026} focus on replayed follow-up views and \citet{do2026} focus on second-view triggering, we retain the initial answer $S_1$ alongside parallel marked $R$ and $Z$ arms and show that $Z-R$ and $Z-S_1$ still diverge on 7B without re-requests or outer downscaling.

\paragraph{Spatial reasoning and perspective-taking.}
Early spatial benchmarks exposed weak relational grounding in VLMs \citep{kamath2023whatsup} and spurred 3D-aware training \citep{chen2024spatialvlm} and multi-view spatial suites \citep{yang2025thinking,ma2025_3dsrbench}. ViewSpatial-Bench benchmarks multi-perspective localization while excluding adjacent directional distractors \citep{li2025}, and SpinBench diagnoses perspective-taking and mental rotation across reference frames \citep{zhangSpinBench2025}. Recent diagnostics separate visual grounding from 3D reasoning via counterfactual interventions \citep{li2026crisp} and 3D agentic tasks \citep{liu2026despatial}, while \citet{ahmed2026egoshift} bound action-only shortcuts in egocentric updating. Holding a deterministic solver fixed, we isolate how action comparators and static option geometry shape reported gains on single-image perspective tasks.

\paragraph{Non-visual shortcuts and multiple-choice scoring.}
Non-visual priors inflate multimodal accuracy from VQA language biases \citep{goyal2017vqav2} and compositionality shortcuts \citep{hsieh2023} to vision-unnecessary leakage \citep{chen2024mmstar} and text-only test-set probes \citep{brownShortcuts2025}. Visible choices further introduce selection and ordering bias \citep{zheng2024pride,pezeshkpour2024order} as well as spatial position and lexical bias \citep{zeno2025,maSpatialLexical2026}, motivating circular option permutation \citep{liu2024mmbench}. Most closely related on the scoring side, \citet{balepurScoreboard2026} show that multiple-choice scoring schemes change which abilities are rewarded and reshuffle model rankings, and \citet{hasan2026} show that unchecked multimodal graders shift stored free-text scores while agreeing on format-compliant subsets. Extending \citet{balepurScoreboard2026} and \citet{hasan2026}, we hold generated, syntactically compliant, option-free directional predictions fixed and trace exactly where angular errors move and which scoring rule rewards them.

\section{Paired Evaluation Protocol}
\label{sec:protocol}

We audit structured VLM pipelines that predict directions with answer choices hidden and map those predictions offline onto multiple-choice candidates. Fixing either the question set or the predicted directions isolates how comparator and scoring choices alter reported gains.

\subsection{Tasks, Models, and Option-Informed Selection}
\label{sec:proto_data}

We evaluate all 1,838 MS-COCO \texttt{val2017} \citep{lin2014coco} items in ViewSpatial-Bench \citep{li2025}: 996 four-choice camera-perspective object view orientation (\texttt{C-OVO}) items over eight $45^\circ$-spaced directions and 842 person-perspective relative direction (\texttt{P-RD}) items (669 four-choice, 173 two-choice). Source images have longest side at most 640\,px across 1,059 unique physical images (779 shared across both tasks), and all cluster-level inference groups by physical image. We use \emph{full-image} for uncropped views ($S_1$, $R$) and \emph{full panel} (\texttt{Full996} on \texttt{C-OVO}) for unconditional item pools.

We evaluate DeepSeek-V4.1-Flash (DeepSeek), Qwen3.5-Flash (Flash), and open-weight Qwen2.5-VL-7B-Instruct (7B) \citep{qwen25vl2025} (coordinate-corrected \texttt{v2}, with \texttt{v1} audited in Section~\ref{sec:checks}). Historical DeepSeek first passes cover all 1,838 items, while re-executed paired second passes cover 567 items across a frozen selection (\texttt{Sel368}: 208 \texttt{C-OVO} \texttt{Sel208} + 160 \texttt{P-RD}, 326 clusters, with one missing DeepSeek \texttt{P-RD} pair giving \texttt{Sel367}) and control split (\texttt{Ctrl200}: 100 \texttt{C-OVO} \texttt{Ctrl100} + 100 \texttt{P-RD}, 187 clusters). \texttt{Sel208} and \texttt{Ctrl100} are image-disjoint, whereas \texttt{Sel368} and \texttt{Ctrl200} share 28 physical images. Both Qwen models cover all 1,838 items (Flash queried 1,831 Stage-2 pairs after 7 invalid $S_1$).

Models predicted directions with choices hidden, but the historical \texttt{Sel368} selector fitted five-fold out-of-fold logistic regressions to historical DeepSeek $\mathrm{Zoom} - S_1$ outcomes using anchor area, a diagonal indicator, and \texttt{margin\_s1}, the gap between the top two original choices (Appendix~\ref{app:data}). Under $\pm 45^\circ$ exclusion, any exact $0^\circ$ prediction on \texttt{C-OVO} is uniquely closest, so none of \texttt{Sel208}'s 184 top-tied items ($\texttt{margin\_s1}=0$) could be exact first-pass hits. The remaining 24 uniquely ranked items also missed exactness empirically, producing DeepSeek's $0/208$ first-pass \texttt{Exact8} rate. No ground truth entered inference, and all \texttt{Sel368}/\texttt{Sel208} inferences condition on this fixed option-informed panel.

\subsection{Parallel Action Fork and Controlled Contrasts}
\label{sec:proto_fork}

Each item begins with one structured \emph{first pass} ($S_1$) on the unmarked full image with the option-free question, returning JSON with \texttt{anchor\_desc}, the anchor box, an initial \texttt{viewing\_axis}, and on \texttt{P-RD} the target box and coarse depth mapped deterministically to a direction (Figure~\ref{fig:overview}a, Appendix~\ref{app:prompts}). From that identical $S_1$ record, evaluation forks into two parallel marked Stage-2 arms that omit the question and request only \texttt{\{"physical\_facing": "..."\}}. The \textbf{marked full-image retry ($R$)} draws a green anchor box on the full image without outer downscaling. The \textbf{marked anchor crop ($Z$)} pads the $S_1$ box, crops, resizes to longest side 768\,px, marks the anchor, and sends the byte-identical within-batch prompt (0 SHA-256 mismatches, Appendix~\ref{app:prompts}). On \texttt{P-RD}, Stage~2 reuses Stage-1 boxes and depth. With uncropped images at most 640\,px, $Z$ enlarges targets and removes clutter \citep{andrews2026}, so cropping, resampling, context removal, and box rendering together form the visual-input shift between $R$ and $Z$.

With item score $y_i^m(a) \in [0, 1]$ on item $i \in \{1,\dots,N\}$, action $a \in \{S_1, R, Z\}$, and scoring rule $m$, common-denominator contrasts in percentage points satisfy
\begin{align}
\Delta_m(a, b) &= \frac{100}{N}\sum_{i=1}^{N} \bigl(y_i^m(a) - y_i^m(b)\bigr), \label{eq:paired_delta}\\
\Delta_m(Z, S_1) &= \Delta_m(Z, R) + \Delta_m(R, S_1). \label{eq:accounting}
\end{align}
Here $\Delta_m(Z, R)$ fixes Stage-2 text and schema, $\Delta_m(R, S_1)$ captures the composite transition into Stage~2, and $\Delta_m(Z, S_1)$ measures the net effect of replacing $S_1$ with $Z$.

\subsection{Direction Scoring, Closed-Form $G$, and Decomposition}
\label{sec:proto_scoring}

On \texttt{C-OVO}, we index the eight camera-frame directions clockwise on $\mathbb{Z}_8 = \{0,\dots,7\}$ with \texttt{away\_from\_camera} $= 0$. For ground truth $g_i$ and prediction $j_i(a)$, the shortest circular step distance is
\begin{equation}
d_i(a) \;=\; \min\bigl(|j_i(a)-g_i|,\; 8 - |j_i(a)-g_i|\bigr),
\label{eq:circ_error}
\end{equation}
with angular error $e_i(a) = 45^\circ d_i(a)$. Six offline rules re-score identical option-free \texttt{C-OVO} predictions without re-querying any model. \textbf{\texttt{Exact8}} scores $\mathbb{I}[e_i(a)=0^\circ]$. \textbf{\texttt{MCE}} measures mean angular error in degrees over valid directions, with error reduction \texttt{MCE} $\downarrow \triangleq \mathrm{MCE}(\text{base}) - \mathrm{MCE}(Z) > 0$ favoring $Z$. \textbf{\texttt{Orig}} projects predictions onto the original ViewSpatial-Bench choices using nearest angular distance and frozen option-order tie-breaking, matching Section~\ref{sec:comparator}'s MCQ rule. \textbf{\texttt{OrigU}} applies the same projection with uniform $1/k$ tie credit. \textbf{\texttt{U35}} computes expected \texttt{OrigU} credit over all $\binom{7}{3}=35$ distractor triples from $\mathbb{Z}_8 \setminus \{g_i\}$, while \textbf{\texttt{U10}} averages over the $\binom{5}{3}=10$ triples that exclude both $\pm 45^\circ$ neighbors of $g_i$.

\begin{proposition}[Closed-Form Adjacent-Exclusion Contrast]
\label{prop:closed_form_G}
Under nearest-distance projection with uniform tie-breaking on $\mathbb{Z}_8$, expected scores at angular error $e \in \{0^\circ, 45^\circ, 90^\circ, 135^\circ, 180^\circ\}$ are rotation and reflection invariant:
\begin{equation}
\begin{aligned}
w^{\mathrm{U35}} &= \left(1,\; \frac{3}{7},\; \frac{1}{14},\; 0,\; 0\right),\\
w^{\mathrm{U10}} &= \left(1,\; \frac{7}{10},\; \frac{1}{20},\; 0,\; 0\right).
\end{aligned}
\label{eq:weights}
\end{equation}
Let $n_e(a)$ count valid predictions in bin $e$ under action $a$, where direction-missing double-zero items under \texttt{Regime P} contribute $0$ to both arms and valid $90^\circ$--$180^\circ$ predictions enter their bins, and let $\Delta n_e = n_e(Z) - n_e(R)$. On any $N$-item \texttt{C-OVO} set, the adjacent-exclusion contrast $G \triangleq \Delta_{\mathrm{U10}}(Z, R) - \Delta_{\mathrm{U35}}(Z, R)$ in percentage points satisfies
\begin{equation}
G \;=\; \frac{100}{N}\left(\frac{19}{70}\,\Delta n_{45} - \frac{3}{140}\,\Delta n_{90}\right).
\label{eq:closed_form_G}
\end{equation}
\end{proposition}

\emph{Proof roadmap.} By dihedral symmetry set $g=0$ and $j=d \in \{0,\dots,4\}$. Counting distractor triples that omit closer directions and crediting ties with twin $2d \bmod 8$ gives Equation~\eqref{eq:weights} (Table~\ref{tab:app_weights}), and summing $w^{\mathrm{U10}} - w^{\mathrm{U35}} = (0, \frac{19}{70}, -\frac{3}{140}, 0, 0)$ yields Equation~\eqref{eq:closed_form_G}. \hfill$\square$

\paragraph{Worked example.}
In Figure~\ref{fig:overview}b ($g=0^\circ$, choices $(0^\circ, 90^\circ, 180^\circ, 270^\circ)$, $R=90^\circ$, $Z=45^\circ$), \texttt{Exact8} gains $0$, whereas $Z$ ties $0^\circ$ and $90^\circ$, giving $+1/2$ under \texttt{OrigU} and $+1$ under \texttt{Orig} ($0$ if $90^\circ$ precedes $0^\circ$). Averaging four-choice sets yields $\frac{5}{14}$ under \texttt{U35} versus $\frac{13}{20}$ under \texttt{U10}, so each $90^\circ\!\to\!45^\circ$ move adds $G_{\text{item}} = +\frac{41}{140}$ ($-\frac{41}{140}$ in reverse) before scaling by $100/N$ in Equation~\eqref{eq:closed_form_G}.

Adjacent exclusion raises $45^\circ$ credit by $+19/70$ ($+27.14$\,pp) and lowers $90^\circ$ credit by $-3/140$ ($-2.14$\,pp), a $38:3$ ratio. Thus $G > 0$ iff $38\Delta n_{45} - 3\Delta n_{90} > 0$: tiny $\Delta n_{45}$ can be overturned by $\Delta n_{90}$ (e.g., $\Delta n_{45}=1$, $\Delta n_{90}=13$ gives $38 - 39 < 0$), whereas large net $45^\circ$ flows dominate. To separate $G$ from the full scoring gap $D \triangleq \Delta_{\mathrm{Orig}}(Z, R) - \Delta_{\mathrm{Exact8}}(Z, R)$, we telescope along $\mathrm{Orig} \to \mathrm{OrigU} \to \mathrm{U10} \to \mathrm{U35} \to \mathrm{Exact8}$:
\begin{equation}
\begin{aligned}
D \;=\;& \underbrace{(\Delta_{\mathrm{Orig}} - \Delta_{\mathrm{OrigU}})}_{T_1:\;\text{tie order}}
\;+\; \underbrace{(\Delta_{\mathrm{OrigU}} - \Delta_{\mathrm{U10}})}_{T_2:\;\text{realized opts}}\\
&+\; \underbrace{(\Delta_{\mathrm{U10}} - \Delta_{\mathrm{U35}})}_{T_3 \,=\, G:\;\text{adj.\ excl.}}
\;+\; \underbrace{(\Delta_{\mathrm{U35}} - \Delta_{\mathrm{Exact8}})}_{T_4:\;\text{4-choice vs.\ exact}}.
\end{aligned}
\label{eq:decomp_D}
\end{equation}
Equation~\eqref{eq:decomp_D} is a path-specific accounting identity for offline eight-way \texttt{C-OVO} re-scoring, with \texttt{U35} serving as the standardized four-choice reference.

\subsection{Missingness Regimes, Inference, and Epistemic Tiers}
\label{sec:proto_stats}

Parse failures on Flash require three accounting regimes. \textbf{\texttt{Regime P}} falls back jointly to valid $S_1$ whenever either Stage-2 arm fails, or scores $0$ if $S_1$ also fails, and serves as primary for paired audits, $G$, $D$, and tests. \textbf{\texttt{Regime C}} retains raw valid $R$ and $Z$ pairs and is primary for \texttt{MCE} and transition counts alongside \texttt{P} valid-direction \texttt{MCE}. \textbf{\texttt{Regime I}} applies independent per-arm fallback for single-arm deployment. Under \texttt{P}, $G_P = (N_C/N_P) G_C$ scales score contrasts by total items $N_P$. For \texttt{MCE}, valid fallbacks set $R = Z = S_1$ with zero error difference, so the \texttt{MCE} improvement scales by valid-direction counts $N_C / N_{V,P}$ ($811/990$ on Flash \texttt{Full996} giving $1.27^\circ$, $155/206$ on Flash \texttt{Sel208} giving $3.06^\circ$), whereas individual arm \texttt{MCE} means do not follow that ratio (Appendix~\ref{app:scoring_math}). DeepSeek and 7B are 100\% valid on \texttt{C-OVO}, so \texttt{P}, \texttt{C}, and \texttt{I} coincide.

All $p$-values use exact two-sided image-cluster sign-flip dynamic programming, where scaling $G$ by $140$ yields integer support $\{-41, -38, -3, 0, +3, +38, +41\}$ (Appendix~\ref{app:scoring_math}). All 95\% CIs use seed-42 cluster bootstrap \citep{cameron2008cluster} (10,000 draws in Section~\ref{sec:comparator}, 20,000 in Section~\ref{sec:scoring}), computed unrounded. Four evidence tiers stay distinct: (i) DeepSeek's development MCQ and diagnostic \texttt{Exact8} contrasts, (ii) separate two-endpoint Holm studies \citep{holm1979} for Flash (prespecified) and 7B (\texttt{v2} coordinate-corrected replication, Table~\ref{tab:fixed}), (iii) locked post-hoc scoring audits (\texttt{Family V} with $m=3$ and \texttt{Family W1-H} with $m=6$, excluding 7B from \texttt{Family V} and disclosing it as an exploratory anchor in \texttt{W1-H}), and (iv) exploratory full panels, rankings, parser sensitivity, and policy replays.

\section{Which Comparison Changes the Answer?}
\label{sec:comparator}

\subsection{Fixed-Selection Contrasts}
\label{sec:comp_fixed}

\begin{table*}[t]
\caption{Crop versus full-image retry ($Z - R$) on the historical selection. \texttt{Orig, Sel368} spans both tasks (\texttt{C-OVO} and \texttt{P-RD}); \texttt{Exact8, Sel208} covers \texttt{C-OVO} only. $R$ and $Z$ count correct answers; W/L counts items answered correctly only by $Z$ or only by $R$. Differences are in percentage points.}
\label{tab:fixed}
\centering\footnotesize
\setlength{\tabcolsep}{2pt}
\begin{tabular*}{\linewidth}{@{\extracolsep{\fill}}llrrrrrrr@{}}
\toprule
Endpoint & Model & $n$ & $R$ & $Z$ & W/L & $Z - R$ [95\% CI] & Raw $p$ & Holm $p$\\
\midrule
Orig, Sel368 & DeepSeek & 367 & 171 & 200 & 42/13 & $+7.90\ [4.05, 11.99]$ & 0.00023 & n/a\\
 & Qwen3.5-Flash & 368 & 195 & 201 & 16/10 & $+1.63\ [-1.08, 4.37]$ & 0.3269 & 0.3269\\
 & Qwen2.5-VL-7B & 368 & 115 & 129 & 27/13 & $+3.80\ [0.54, 7.12]$ & 0.0385 & 0.0770\\
\midrule
Exact8, Sel208 & DeepSeek & 208 & 26 & 55 & 32/3 & $+13.94\ [8.65, 19.23]$ & $4.18\!\times\!10^{-7}$ & n/a\\
 & Qwen3.5-Flash & 208 & 30 & 36 & 8/2 & $+2.88\ [0.00, 5.77]$ & 0.1094 & 0.2188\\
 & Qwen2.5-VL-7B & 208 & 26 & 23 & 5/8 & $-1.44\ [-4.81, 1.92]$ & 0.5811 & 0.5811\\
\bottomrule
\end{tabular*}
\par\smallskip
\begin{minipage}{\linewidth}\footnotesize
The selector used historical DeepSeek outcomes and option-derived features; one DeepSeek pair is unavailable (Appendix~\ref{app:data}). DeepSeek rows report development and diagnostic contrasts. Flash and coordinate-corrected 7B (\texttt{v2}) each use a separate two-test Holm correction. Intervals are unadjusted 95\% image-cluster bootstrap intervals (10,000 draws); $p$-values use exact two-sided cluster sign flips.
\end{minipage}
\end{table*}

Table~\ref{tab:fixed} separates DeepSeek's development and diagnostic contrasts on the historical selection from the two Qwen replications. DeepSeek beats full-image retries on both \texttt{Orig} and \texttt{Exact8}, and also beats a higher-budget single-pass baseline $S_{1,\mathrm{hi}}$ (1,536\,px, 512 tokens: $145 \to 200$, $+14.99$\,pp, $p = 3.29\!\times\!10^{-8}$). Neither Qwen study clears its two-endpoint Holm threshold at $\alpha = 0.05$. The control-panel estimates were small for all three models (Appendix~\ref{app:extended}). Because \texttt{Sel368} was selected from historical DeepSeek outcomes and option-derived margin, Table~\ref{tab:fixed} is descriptive per model, with formal same-item cross-model testing reserved for Section~\ref{sec:scoring}.

\subsection{Divergent Comparators on Full 1,838-Item Panels}
\label{sec:comp_full}

\begin{figure*}[t]
\centering
\includegraphics[width=0.92\textwidth]{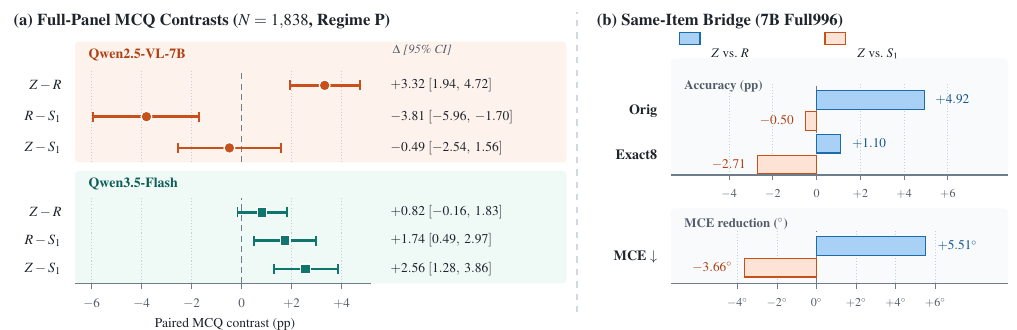}
\vspace{-4pt}
\caption{Comparator sensitivity and same-item scoring bridge. (a) Full-panel MCQ contrasts ($N=1{,}838$, exploratory, \texttt{Regime P}, 1,059 clusters, 95\% bootstrap CIs, 10,000 draws): 7B ($S_1/R/Z$: $1{,}035/965/1{,}026$) beats $R$ without beating $S_1$, whereas Flash ($1{,}312/1{,}344/1{,}359$; 1,600 valid, 229 joint fallbacks, 9 double-zeros) improves in both views with all $+32$ net $R-S_1$ hits in \texttt{P-RD}. (b) 7B \texttt{Full996} bridge ($N=996$, 100\% valid; hits $S_1/R/Z$: \texttt{Orig} $672/618/667$, \texttt{Exact8} $385/347/358$): swapping $R\!\to\!S_1$ flips all metrics negative, while \texttt{Orig}$\!\to\!$\texttt{Exact8} cuts $Z-R$ from $+4.92$ to $+1.10$\,pp despite $-5.51^\circ$ \texttt{MCE} (full tests in Appendix Table~\ref{tab:bridge}).}
\label{fig:comparator}
\vspace{-8pt}
\end{figure*}

On the full 1,838-item panel (1,059 image clusters, exploratory), Equation~\eqref{eq:accounting} reveals opposite Stage-2 wrapper shifts on 7B and Flash (Figure~\ref{fig:comparator}a).

\paragraph{Qwen2.5-VL-7B: cropping beats $R$ without beating $S_1$.}
On 7B, all 1,838 Stage-2 pairs (3,676 responses) pass strict JSON with zero re-requests and no outer downscaling (Section~\ref{sec:checks}). Even without the retry failure modes noted by \citet{andrews2026}, the full-image retry yielded 70 fewer correct answers than the first pass (Figure~\ref{fig:comparator}a). Cropping offset most of this net loss, yet its overall accuracy remained close to the first-pass estimate ($p = 0.6805$). Of the 213 initially correct answers lost on retry, cropping recovered 65. On \texttt{C-OVO}, $S_1\!\to\!R$ degrades orientation directly, raising mean circular error from $41.43^\circ$ to $50.60^\circ$. Appendix~\ref{app:controls} separately probes Stage-2 prompt factors on DeepSeek without extrapolating to 7B.

\paragraph{Qwen3.5-Flash: both follow-up views beat $S_1$, sensitive to fallback and parsing.}
Under strict common fallback (\texttt{Regime P}, primary paired audit), both follow-up views beat $S_1$ on Flash, leaving a modest crop-over-retry edge (Figure~\ref{fig:comparator}a, Table~\ref{tab:flash_sens}), with all $+32$ net $R - S_1$ gains in \texttt{P-RD}. Under strict parsing, the retry also corrected 70 of the 97 errors fixed by cropping. Switching to independent fallback (\texttt{I}) models single-arm deployment, whereas switching to post-hoc single-JSON extraction (\texttt{SJ-P}) widened the $Z - R$ gap from both sides: the crop gained 10 correct answers and the retry lost 13 relative to shared fallback under strict parsing (full counts, reverse overlaps, and additional tests in Appendix~\ref{app:extended}).

\paragraph{DeepSeek selection shift.}
DeepSeek improved on \texttt{Sel367} when it revisited the full image ($133 \to 171$). Selection on first-pass performance makes regression to the mean plausible, while the second pass also changed the prompt and marking, so the separate contributions remain unresolved (on \texttt{Ctrl200}, $\Delta(R, S_1) = +1.50$\,pp, $p = 0.648$).

\begin{table}[t]
\caption{Exploratory sensitivity of Qwen3.5-Flash gains to parsing and fallback on 1,838 items (1,059 clusters). All differences are in pp; W/L and raw $p$ compare $Z$ against $R$.}
\label{tab:flash_sens}
\centering\footnotesize
\setlength{\tabcolsep}{2pt}
\begin{tabular*}{\linewidth}{@{\extracolsep{\fill}}lrrrrr@{}}
\toprule
Rule & $Z - S_1$ & $R - S_1$ & $Z - R$ & W/L & Raw $p$\\
\midrule
P & $+2.56$ & $+1.74$ & $+0.82$ & 47/32 & 0.1331\\
I & $+2.94$ & $+1.85$ & $+1.09$ & 58/38 & 0.0618\\
SJ-P & $+3.10$ & $+1.03$ & $+2.07$ & 81/43 & 0.0012\\
\bottomrule
\end{tabular*}
\par\smallskip
\begin{minipage}{\linewidth}\footnotesize
P and I use strict JSON with shared and independent fallback, respectively; SJ-P uses post-hoc single-JSON extraction with shared fallback. P is the primary paired audit. W/L and Raw $p$ compare $Z$ against $R$ only (full counts and extra tests in Appendix~\ref{app:extended}).
\end{minipage}
\end{table}

\subsection{Bridging Comparators and Scoring on Identical Items}
\label{sec:comp_bridge}

Figure~\ref{fig:comparator}b aligns comparator and scoring swaps on 7B's 996 \texttt{C-OVO} items (100\% valid, full counts and tests in Appendix Table~\ref{tab:bridge}). Comparing $Z$ to $R$ under \texttt{Orig} yields a clear gain, whereas swapping only the comparator to $S_1$ causes all three point estimates to change sign (with weak evidence on \texttt{Orig}, $p = 0.7598$, alongside worse \texttt{Exact8} and circular error). Holding $Z$ versus $R$ fixed and replacing \texttt{Orig} with \texttt{Exact8} cuts the accuracy gain sharply even as circular error falls by $5.51^\circ$ (a descriptive $16/996 = 1.61$\,pp \texttt{Orig}$-$\texttt{Exact8} gap difference across comparators). Section~\ref{sec:scoring} traces this divergence to $45^\circ$ error flows and shows in Figure~\ref{fig:scoring} how one distractor rule pushes models in opposite directions on identical items.

\section{What Improved in the Direction Estimate?}
\label{sec:scoring}

Holding option-free \texttt{C-OVO} predictions fixed, we measure how much of a multiple-choice gain reflects exact directional improvement rather than distractor geometry or tie-breaking.

\subsection{Option-Structure Audit and the 7B \texttt{Full996} Gap}
\label{sec:scoring_audit}

Non-visual benchmark regularities can often be exposed by text-only test-set probes \citep{brownShortcuts2025}. Here an analytic option-spacing check reveals a deterministic rule: all 996 \texttt{C-OVO} items exclude both $\pm 45^\circ$ neighbors of ground truth \citep{li2025}, with the 10 remaining triples nearly uniform ($\chi^2_9 = 8.34$, max deviation $1.67$\,pp). Using only circular distances among the four options, an image-free rule picking an option without a $\pm 45^\circ$ neighbor scores $619.5/996 = 62.20\%$ under uniform ties (300 unique, 582 two-way, 114 four-way ties, with \texttt{P-RD} also excluding adjacent distractors across all 842 items for a $59.59\%$ blind baseline, Appendix~\ref{app:extended}). Our models never see choices and cannot exploit this cue directly.

Instead, adjacent exclusion reshapes offline projection. On 7B \texttt{Full996} (Figure~\ref{fig:comparator}b, Appendix Table~\ref{tab:bridge}), cropping adds 49 \texttt{Orig} versus 11 \texttt{Exact8} hits ($D = +3.82$\,pp, $p = 5.98\times 10^{-4}$) as predictions within $45^\circ$ rise from 720 to 781 ($+6.12$\,pp, $p = 9.40\times 10^{-8}$). Holding \texttt{Exact8} fixed, \texttt{Orig} logs 58 wrong-to-right flips (all entering $45^\circ$ from $90^\circ$ or $135^\circ$) against 20 reverse flips, including one $45^\circ\!\to\!45^\circ$ flip under asymmetric options (Table~\ref{tab:app_7b_matrix}, Figure~\ref{fig:7b_transitions}).

\subsection{Adjacent Exclusion as a Bidirectional Scoring Lens}
\label{sec:scoring_lens}

\begin{figure*}[t]
\centering
\includegraphics[width=0.92\textwidth]{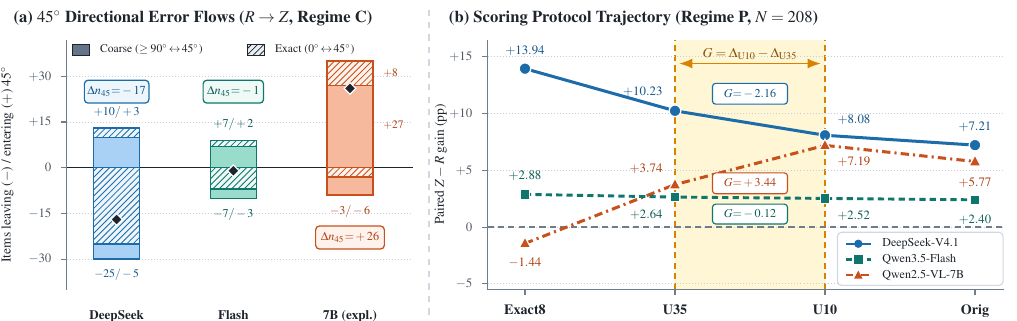}
\vspace{-4pt}
\caption{Bidirectional scoring sensitivity on identical 208 \texttt{C-OVO} items (\texttt{Sel208}). (a) $R\!\to\!Z$ directional error flows into/out of $45^\circ$ (\texttt{Regime C}: DeepSeek $N=208$, Flash $N=155$, 7B $N=208$, exploratory): DeepSeek refines 25 items $45^\circ\!\to\!0^\circ$ ($\Delta n_{45}=-17$), 7B adds 27 coarse and 8 exact flows into $45^\circ$ ($\Delta n_{45}=+26$), and Flash nearly cancels ($\Delta n_{45}=-1$). (b) Paired $Z-R$ gains on \texttt{Regime P} ($N=208$) across \texttt{Exact8}, \texttt{U35}, \texttt{U10}, and \texttt{Orig}, bracketing $G$ strictly on \texttt{U35}--\texttt{U10} (Table~\ref{tab:scoring}).}
\label{fig:scoring}
\vspace{-8pt}
\end{figure*}

By Proposition~\ref{prop:closed_form_G}, the sign of $G$ is governed by $38\Delta n_{45} - 3\Delta n_{90}$, which is dominated by $38\Delta n_{45}$ on large observed flows. Splitting $\Delta n_{45} = (n_{0\to 45} - n_{45\to 0}) + (n_{\ge 90\to 45} - n_{45\to \ge 90})$ separates exact-versus-near shifts from coarse-versus-near shifts (Figure~\ref{fig:scoring}a). Table~\ref{tab:scoring} decomposes the full \texttt{Orig} minus \texttt{Exact8} gap $D = T_1 + T_2 + G + T_4$ alongside complete-case circular error reductions.

\begin{table*}[t]
\caption{How scoring changes the measured crop gain on \texttt{C-OVO}. Along the specified path, $D = \Delta_{\mathrm{Orig}} - \Delta_{\mathrm{Exact8}} = T_1 + T_2 + G + T_4$, where each $\Delta$ compares $Z$ with $R$ in \texttt{Regime P} (pp).}
\label{tab:scoring}
\centering\footnotesize
\setlength{\tabcolsep}{2pt}
\begin{tabular*}{\linewidth}{@{\extracolsep{\fill}}llrrrrrlrr@{}}
\toprule
Slice & Model & Ties $T_1$ & Sets $T_2$ & Exclusion $G$ [95\% CI] & Credit $T_4$ & Gap $D$ & $G$ test & MCE gain & $n_C$\\
\midrule
Sel208 & DeepSeek & $-2.64$ & $+1.78$ & $-2.16\ [-3.85, -0.50]$ & $-3.71$ & $-6.73$ & V2 (0.0411) & $+10.60^\circ$ & 208\\
 & Flash & $+0.24$ & $-0.36$ & $-0.12\ [-1.28, 1.05]$ & $-0.24$ & $-0.48$ & Secondary & $+4.06^\circ$ & 155\\
 & 7B & $+0.96$ & $-2.38$ & $+3.44\ [1.80, 5.13]$ & $+5.19$ & $+7.21$ & Exploratory & $+8.44^\circ$ & 208\\
\midrule
Full996 & Flash & $+0.10$ & $-0.05$ & $+0.12\ [-0.33, 0.56]$ & $+0.13$ & $+0.30$ & V1 (1.0000) & $+1.55^\circ$ & 811\\
 & 7B & $+0.30$ & $+0.07$ & $+1.39\ [0.71, 2.09]$ & $+2.05$ & $+3.82$ & Exploratory & $+5.51^\circ$ & 996\\
\midrule
Ctrl100 & DeepSeek & $0.00$ & $+0.05$ & $+0.02\ [-1.56, 1.54]$ & $-0.07$ & $0.00$ & V3 (1.0000) & $-0.90^\circ$ & 100\\
\bottomrule
\end{tabular*}
\par\smallskip
\begin{minipage}{\linewidth}\footnotesize
In \texttt{Regime P}, $T_1$ is tie order, $T_2$ realized distractor sets vs.\ \texttt{U10}, $G$ adjacent exclusion vs.\ \texttt{U35} (pointwise 95\% cluster bootstrap CIs, 20,000 draws), and $T_4$ partial credit under \texttt{U35} (pp, rounded separately). \texttt{V1}--\texttt{V3} show Holm-adjusted $p$ across \texttt{Family V} ($m{=}3$; 7B exploratory anchor excluded). MCE gain is $\mathrm{MCE}(R){-}\mathrm{MCE}(Z)$ on $n_C$ valid pairs in \texttt{Regime C} (Flash \texttt{P} MCE and 10-stratum deltas in Appendix~\ref{app:extended}).
\end{minipage}
\end{table*}

\paragraph{DeepSeek (\texttt{Sel208}, locked \texttt{V2}): negative $G$ compresses gains.}
Across 25 items where cropping refined DeepSeek from $45^\circ$ to $0^\circ$, \texttt{Orig} had already credited 18 retries, yielding only 7 new \texttt{Orig} hits (retry credit breakdown in Appendix~\ref{app:extended}). Under standardized expectations, each $45^\circ\!\to\!0^\circ$ move adds $+0.30$ under \texttt{U10} versus $+4/7$ under \texttt{U35}. Because cropping moves predictions out of $45^\circ$ (Figure~\ref{fig:scoring}a), partial credit reduced the DeepSeek gain relative to exact matching, and excluding adjacent distractors reduced it further relative to \texttt{U35} (Table~\ref{tab:scoring}).

\paragraph{Qwen2.5-VL-7B (\texttt{Sel208} and \texttt{Full996}, exploratory anchor): two-source positive $G$.}
On the same 208 items, 7B flows strongly into $45^\circ$, producing positive $G$ from two distinct sources (Table~\ref{tab:scoring}). Net $+21$ coarse-to-near recoveries supply $+2.74$\,pp, while net $+5$ exact-to-near regressions add $+0.65$\,pp alongside $+0.05$\,pp from $\Delta n_{90} = -5$, because adjacent exclusion shrinks regression penalties from $-4/7$ to $-3/10$. Crucially, partial credit ($T_4$, \texttt{Exact8} to \texttt{U35}) already moves 7B's estimated gain on \texttt{Sel208} above zero, and adjacent exclusion ($G$, \texttt{U35} to \texttt{U10}) increases it further (Figure~\ref{fig:scoring}b). On \texttt{Full996}, the exact-match gain was already positive (Table~\ref{tab:app_decomp}).

\paragraph{Flash and DeepSeek \texttt{Ctrl100} (locked \texttt{V1}, \texttt{V3}): near-zero $G$.}
On Flash \texttt{Sel208}, net near-to-exact refinements (seven $45^\circ\!\to\!0^\circ$ moves against two in reverse) and coarse-to-near recoveries nearly cancel, keeping $G$ near zero (Figure~\ref{fig:scoring}a), as do locked slices Flash \texttt{Full996} and DeepSeek \texttt{Ctrl100} (Table~\ref{tab:scoring}).

\paragraph{Retry error composition on \texttt{Sel208}.}
The two models tied on exact retry accuracy (26 hits), yet DeepSeek produced 148 near misses ($45^\circ$) and 7B produced 86 (34 versus 96 coarse errors at $\ge 90^\circ$). Even with identical strict retry accuracy, differing non-exact error compositions are accompanied by opposite scoring shifts under the same rule.

\subsection{Cross-Model Contrasts, Decomposition, and Missingness}
\label{sec:scoring_heterogeneity}

\begin{table}[t]
\caption{Same-item differences in $G$ between models (\texttt{Family W1-H}, \texttt{Regime P}). Each row subtracts the second model from the first in percentage points.}
\label{tab:same_item}
\centering\footnotesize
\setlength{\tabcolsep}{2pt}
\begin{tabular*}{\linewidth}{@{\extracolsep{\fill}}llrr@{}}
\toprule
Slice & Model pair & $\Delta G$ [95\% CI] & Holm $p$\\
\midrule
Sel208 & DeepSeek $-$ Flash & $-2.04\ [-4.21, 0.11]$ & 0.2874\\
 & DeepSeek $-$ 7B & $-5.60\ [-8.03, -3.20]$ & $5.28\!\times\!10^{-5}$\\
 & Flash $-$ 7B & $-3.56\ [-5.64, -1.52]$ & 0.0047\\
\midrule
Ctrl100 & DeepSeek $-$ Flash & $-0.25\ [-2.49, 1.94]$ & 0.9545\\
 & DeepSeek $-$ 7B & $+1.09\ [-0.90, 3.07]$ & 0.9545\\
 & Flash $-$ 7B & $+1.34\ [-0.86, 3.59]$ & 0.9545\\
\bottomrule
\end{tabular*}
\par\smallskip
\begin{minipage}{\linewidth}\footnotesize
Holm adjustment covers all six paired contrasts. Differences use unrounded $G$ values. Table~\ref{tab:app_contrasts} reports raw $p$-values and complete-case checks.
\end{minipage}
\end{table}

Table~\ref{tab:same_item} shows that on \texttt{Sel208}, both cloud models differ sharply from 7B after Holm correction, whereas DeepSeek versus Flash does not clear the threshold and \texttt{Ctrl100} estimates carry wide intervals. We report each fixed slice separately without inferring a slice-by-model interaction from the significance difference. Because \texttt{Family W1-H} is a locked post-hoc audit with 7B as an exploratory anchor, these contrasts do not imply an inherent model-level sign for $G$. In a review-stage exploratory check (Appendix~\ref{app:retry_std}), reweighting both models to a common retry-error distribution substantially narrows the DeepSeek-versus-7B gap and its interval spans zero; because retry error is a model output, standardization changes the estimand and leaves the locked comparison in Table~\ref{tab:same_item} intact.

By the cumulative error identity in Appendix~\ref{app:scoring_math} (Equation~\eqref{eq:fsd}), whenever cropping is no worse than retrying at every cumulative angular-error threshold, all error-only monotone rules yield non-negative gains. Only when cumulative curves cross, as on 7B \texttt{Sel208}, can such rules reverse direction, while realized option geometry and tie order still require separate auditing.

Appendix Tables~\ref{tab:app_decomp} and \ref{tab:app_ranking} report all 10-stratum deltas, angular flows, four-term decompositions, and tie-aware rankings, resolving 7B \texttt{Sel208}'s exploratory flip from $S_1 > R > Z$ (\texttt{Exact8}) to $Z > S_1 > R$ (\texttt{Orig}). Partial credit first moved $Z$ ahead of $R$. The original tie order then shifted $Z - S_1$ from $-2.40$ to $+1.44$\,pp ($+3.85$\,pp, exploratory), while \texttt{OrigU}, \texttt{U35}, \texttt{U10}, and \texttt{MCE} retain $S_1 > Z > R$. Table~\ref{tab:scoring} takes $R$ as reference.

Missingness affects only Flash ($81.4\%$ valid pairs on \texttt{Full996}, $74.5\%$ on \texttt{Sel208}), whose $G$ stays small across all four regimes (\texttt{P}, \texttt{C}, \texttt{I}, \texttt{M}, Appendix~\ref{app:extended}). Restricting \texttt{Sel208} to the strict 155-item three-model intersection preserves the contrast direction against 7B (Table~\ref{tab:app_contrasts}), and cropping lowers circular error across all valid \texttt{Sel208} slices even when \texttt{Orig} and \texttt{Exact8} disagree.

\section{Implementation Checks and Audit Checklist}
\label{sec:checks}

Auditing our Qwen2.5-VL-7B pipeline exposed a silent coordinate-frame bug: first-pass boxes were emitted in processor grid pixels (\texttt{image\_grid\_thw} $\times 14$, patch~14) rather than $0$--$1000$ normalized coordinates assumed in \texttt{v1}. Re-normalizing by $(W_{\mathrm{proc}}, H_{\mathrm{proc}})$ in \texttt{v2} with $S_1$ text fixed (clipping 5 anchor and 2 target boxes) lifted agreement on a 1,716-item inter-model proxy (historical DeepSeek and Flash boxes at $\mathrm{IoU} \ge 0.75$) from $41.2\%$ to $97.6\%$ center coverage and $0.042$ to $0.962$ median IoU (Figure~\ref{fig:coord_qa}, Appendix~\ref{app:prompts}). Across all 1,838 items, \texttt{v2} shifted $\Delta(Z, R)$ jointly by $+10.23$\,pp ($95\%$ CI $[7.79, 12.69]$, $p = 1.74\!\times\!10^{-15}$; $Z$ rose $+10.94$\,pp, $R$ moved $+0.71$\,pp). Because \texttt{v2} updated drawing, cropping, and \texttt{P-RD} geometry jointly and \texttt{v1} lacked a pinned revision (\texttt{v2}: \texttt{cc594898}, 32/32 deterministic), this jump reflects a joint version shift.

Syntactic compliance differs from geometric usability and parser stability. On 7B (\texttt{v2}), despite 100\% strict-JSON compliance with zero re-requests, 1,782 items ($996$ \texttt{C-OVO}, $786$ \texttt{P-RD}) are geometrically scoreable because 56 \texttt{P-RD} items emit zero displacement vectors (complete-case $\Delta(Z, R) = +3.42$\,pp, Appendix~\ref{app:prompts}). On Flash, post-hoc single-JSON extraction not only widens full-panel \texttt{Orig} $\Delta(Z, R)$ (Table~\ref{tab:flash_sens}), but on the separate fixed-selection endpoints (\texttt{Sel368} \texttt{Orig} and \texttt{Sel208} \texttt{Exact8}) also lowers both Holm $p$-values below $0.05$ ($0.0468$ and $0.0449$, raw counts in Appendix~\ref{app:extended}), leaving the primary strict-JSON conclusion intact. Appendix~\ref{app:budget} (Tables~\ref{tab:policy}--\ref{tab:app_curves}, Figure~\ref{fig:budget_latency}) audits exploratory 20\% call-budget policies ($K = 368$) on 7B: piecewise \texttt{Geometry} ($-A$ on \texttt{C-OVO}, $-(A + 0.1m)$ on \texttt{P-RD}) beats $S_1$ ($p = 0.0197$) without outperforming \texttt{Area} ($p = 0.0654$) or \texttt{Entropy} ($p = 0.3112$), while transferring DeepSeek's selection degrades accuracy.

\noindent\textbf{Five-point audit checklist.}
Structured directional evaluations benefit from five routine checks. (1) Report $(S_1, R, Z)$ together, separating common (\texttt{P}) from deployment (\texttt{I}) fallback. (2) Pair \texttt{Orig} with \texttt{Exact8} and \texttt{MCE} under complete-case (\texttt{C}) and paired (\texttt{P}) valid denominators. (3) Audit distractor geometry and tie-breaking with \texttt{OrigU} and \texttt{U35}. (4) Verify coordinate frames while separating unrequested calls, parse failures, parser sensitivity, and geometric degeneracy. (5) Keep development contrasts, prespecified endpoints, coordinate-corrected replications, locked post-hoc audits, and exploratory replays distinct.

\section{Limitations and Conclusion}
\label{sec:discussion}

\paragraph{Limitations.}
Four boundaries govern our findings. First, we audit two MS-COCO \texttt{val2017} ViewSpatial-Bench tasks (1,838 items) across three models (567 paired DeepSeek items); with images at most 640\,px, cropping enlarges targets and removes clutter rather than restoring outer-downscaled detail, establishing neither a universal crop effect nor a capacity law. Second, \texttt{Sel368}/\texttt{Sel208} used historical DeepSeek outcomes and candidate-based margin with 7B \texttt{v2} as an exploratory anchor; reweighting both models to a common retry-error distribution substantially narrows the observed difference in $G$ with an interval spanning zero (Appendix~\ref{app:retry_std}), so these contrasts do not imply a fixed model-level sign. Third, \texttt{Exact8}, \texttt{MCE}, and \texttt{U35}/\texttt{U10} re-score fixed predictions against discrete eight-way labels offline rather than continuous geometry \citep{zongTangram2026} or visible-option prompting \citep{zeno2025}. Fourth, $S_1\!\to\!R$ changes marking, wording, and schema jointly, cloud APIs lacked immutable fingerprints (\texttt{P0-C} lacked client timestamps), 7B logged \texttt{cc594898} at runtime, and Appendix~\ref{app:budget} latencies are stage-summed estimates.

\paragraph{Conclusion.}
A retry measures what a crop adds to a second look, keeping the initial answer tests if the extra step helped, and angular errors reveal which directional changes earned credit. Swapping comparators reverses all three point estimates on 7B's camera-orientation items, while holding predictions fixed shows that excluding adjacent distractors can compress gains on one model and amplify measured gains on another via $45^\circ$ error flows.

The audit adapts to other discrete directional tasks with explicitly specified candidate sets and scoring rules by enumerating credit over ground truth, prediction, options, and tie order. Under rotationally and reflection-symmetric option sampling with uniform tie-breaking, expected credit depends only on absolute angular error, whereas asymmetric options can break that collapse (Figure~\ref{fig:7b_transitions}). Pairing $(S_1, R, Z)$ contrasts with exact accuracy, circular error, standardized choice baselines, and coordinate and validity audits catches these distortions without retraining models.

\clearpage
\section*{AI Disclosure Statement}
Generative AI tools were used in a limited assistive capacity for language polishing, figure formatting and polishing, and literature organization. All outputs were reviewed and verified by the authors, who take full responsibility for the content, analyses, citations, and conclusions of this manuscript.

\section*{Impact Statement}
This work audits how evaluation choices, including action comparators, multiple-choice distractor geometry, tie-breaking rules, parser fallbacks, and bounding-box coordinate frames, shape reported spatial reasoning gains in vision--language models. Its primary broader impact is improved measurement reliability. Inflated spatial accuracy estimates can mislead downstream deployment in robotics, assistive navigation, and human--robot interaction, so documenting when apparent gains reflect Stage-2 wrapper effects or $45^\circ$-tolerant multiple-choice credit rather than exact directional improvement reduces overconfidence in visual perception systems. Because our analysis uses existing MS-COCO \texttt{val2017} and ViewSpatial-Bench records without collecting new human data or redistributing raw photographs, it introduces minimal privacy risk, and our recommendations apply strictly to evaluation auditing rather than creating new offensive capabilities.

\bibliography{references}

@inproceedings{ma2026,
  title={What Does Vision Tool-Use Reinforcement Learning Really Learn? {D}isentangling Tool-Induced and Intrinsic Effects for Crop-and-Zoom},
  author={Ma, Yan and Zhang, Weiyu and Li, Tianle and Du, Linge and Shen, Xuyang and Liu, Pengfei},
  booktitle={Proceedings of the 43rd International Conference on Machine Learning},
  series={Proceedings of Machine Learning Research},
  volume={306},
  pages={85238--85261},
  year={2026},
  publisher={PMLR},
  url={https://proceedings.mlr.press/v306/ma26as.html}
}

@article{andrews2026,
  title={Why Looking Again Works: A Causal Audit of Training-Free Visual Tool Use},
  author={Andrews, Aidan},
  journal={arXiv preprint arXiv:2612.08138},
  year={2026}
}

@article{do2026,
  title={Look Again, Then Trust: Question-Conditioned Zooming for Low-Resolution {VLM} Inference},
  author={Do, Tan N. and Nguyen, Tu A. and Truong, Lan V.},
  journal={arXiv preprint arXiv:2612.05322},
  year={2026}
}

@inproceedings{lin2026,
  title={{AdaptVision}: Efficient Vision-Language Models via Adaptive Visual Acquisition},
  author={Lin, Zichuan and Liu, Yicheng and Yang, Yang and Tao, Lvfang and Ye, Deheng},
  booktitle={Proceedings of the IEEE/CVF Conference on Computer Vision and Pattern Recognition},
  pages={11923--11932},
  year={2026}
}

@inproceedings{zeno2025,
  title={Choosing `Right' from Wrong: A Closer Look at Selection Bias in Spatial Multiple-Choice Questions in Large Multimodal Models},
  author={Zeno, Giselle and Jedidi, Nour and Gomez, Steven R.},
  booktitle={Proceedings of the IEEE/CVF Conference on Computer Vision and Pattern Recognition Workshops},
  pages={535--544},
  year={2025}
}

@inproceedings{hsieh2023,
  title={{SugarCrepe}: Fixing Hackable Benchmarks for Vision-Language Compositionality},
  author={Hsieh, Cheng-Yu and Zhang, Jieyu and Ma, Zixuan and Kembhavi, Aniruddha and Krishna, Ranjay},
  booktitle={Advances in Neural Information Processing Systems},
  volume={36},
  year={2023}
}

@article{li2025,
  title={{ViewSpatial-Bench}: Evaluating Multi-perspective Spatial Localization in Vision-Language Models},
  author={Li, Dingming and Li, Hongxing and Wang, Zixuan and Yan, Yuchen and Zhang, Hang and Chen, Siqi and Hou, Guiyang and Jiang, Shengpei and Zhang, Wenqi and Shen, Yongliang and Lu, Weiming and Zhuang, Yueting},
  journal={arXiv preprint arXiv:2505.21500},
  year={2025}
}

@article{hasan2026,
  title={{Same Outputs, Different Scores: Auditing the Unchecked Graders of Multimodal LLM Benchmarks}},
  author={Hasan, Ahmad Jarjis and Lwowski, Jonathan},
  journal={arXiv preprint arXiv:2611.03377},
  year={2026}
}

@article{li2026crisp,
  title={{From Hallucination to Grounding: Diagnosing Visual Spatial Intelligence via CRISP}},
  author={Li, Zhixing and Yu, Yinan},
  journal={arXiv preprint arXiv:2606.26535},
  year={2026}
}

@article{liu2026despatial,
  title={{DeSpatial: The devil of Agentic Spatial Reasoning Lies in 3D Itself}},
  author={Liu, Yifei and Zhou, Xiaolong and Gong, Ziyang and Zhou, Yifan and Gao, Yuanyuan and Gong, Yuning and Yang, Yuchen and Zhang, Hongjie and Yang, Xue and Sun, Xiao and Zhong, Zhihang},
  journal={arXiv preprint arXiv:2610.20990},
  year={2026}
}

@article{ahmed2026egoshift,
  title={{EgoShift: Bounding the Action-Only Shortcut in Egocentric Spatial Updating for Vision-Language Models}},
  author={Ahmed, Faisal and Quarles, John and Desai, Kevin},
  journal={arXiv preprint arXiv:2612.20218},
  year={2026}
}

@inproceedings{tong2024cambrian,
  title={{Cambrian-1}: A Fully Open, Vision-Centric Exploration of Multimodal {LLMs}},
  author={Tong, Shengbang and Brown, Ellis and Wu, Penghao and Woo, Sanghyun and Middepogu, Manoj and Akula, Sai Charitha and Yang, Jihan and Yang, Shusheng and Iyer, Adithya and Pan, Xichen and Wang, Ziteng and Fergus, Rob and LeCun, Yann and Xie, Saining},
  booktitle={Advances in Neural Information Processing Systems},
  volume={37},
  year={2024}
}

@inproceedings{lin2014coco,
  title={Microsoft {COCO}: Common Objects in Context},
  author={Lin, Tsung-Yi and Maire, Michael and Belongie, Serge and Hays, James and Perona, Pietro and Ramanan, Deva and Doll{\'a}r, Piotr and Zitnick, C. Lawrence},
  booktitle={Computer Vision -- ECCV 2014},
  series={Lecture Notes in Computer Science},
  volume={8693},
  pages={740--755},
  year={2014},
  publisher={Springer}
}

@article{holm1979,
  title={A Simple Sequentially Rejective Multiple Test Procedure},
  author={Holm, Sture},
  journal={Scandinavian Journal of Statistics},
  volume={6},
  number={2},
  pages={65--70},
  year={1979}
}

@inproceedings{balepurScoreboard2026,
  title={Check The Scoreboard: An Analysis of Scoring Schemes on Multiple-Choice Evaluation},
  author={Balepur, Nishant and Xu, Paiheng and Ai, Wei and Choi, Eunsol and Rudinger, Rachel and Boyd-Graber, Jordan},
  booktitle={Proceedings of the 2026 Conference on Empirical Methods in Natural Language Processing},
  pages={246--276},
  year={2026},
  publisher={Association for Computational Linguistics},
  url={https://aclanthology.org/2026.emnlp-main.11/}
}

@article{brownShortcuts2025,
  title={Benchmark Designers Should ``Train on the Test Set'' to Expose Exploitable Non-Visual Shortcuts},
  author={Brown, Ellis and Yang, Jihan and Yang, Shusheng and Fergus, Rob and Xie, Saining},
  journal={arXiv preprint arXiv:2511.04655},
  year={2025}
}

@inproceedings{maSpatialLexical2026,
  title={Mechanistic Diagnostics of Spatial Lexical Bias in Multimodal Large Language Model Spatial Reasoning},
  author={Ma, Chuang and Liu, Qianying and Obuchi, Tomoyuki and Cheng, Fei and Yang, Wang and Cai, Sudong and Zheng, Shuyuan and Aizawa, Akiko and Kurohashi, Sadao},
  booktitle={Proceedings of the 2026 Conference on Empirical Methods in Natural Language Processing},
  pages={58517--58543},
  year={2026},
  publisher={Association for Computational Linguistics},
  url={https://aclanthology.org/2026.emnlp-main.2575/}
}

@article{liuSeer2026,
  title={{SEER}: A Self-Grounded Evidence Interface for Controlled Spatial Relation Classification},
  author={Liu, Feixiang and Wang, Likun and Qiu, Qiang and Xu, Hui and Shen, Huawei and Cheng, Xueqi},
  journal={arXiv preprint arXiv:2608.03631},
  year={2026}
}

@article{zhangSpinBench2025,
  title={{SpinBench}: Perspective and Rotation as a Lens on Spatial Reasoning in {VLMs}},
  author={Zhang, Yuyou and Corcodel, Radu and Hori, Chiori and Cherian, Anoop and Zhao, Ding},
  journal={arXiv preprint arXiv:2509.25390},
  year={2025}
}

@article{qwen25vl2025,
  title={{Qwen2.5-VL} Technical Report},
  author={{Qwen Team}},
  journal={arXiv preprint arXiv:2502.13923},
  year={2025}
}

@inproceedings{wu2024vstar,
  title={{V*}: Guided Visual Search as a Core Mechanism in Multimodal {LLMs}},
  author={Wu, Penghao and Xie, Saining},
  booktitle={Proceedings of the IEEE/CVF Conference on Computer Vision and Pattern Recognition},
  pages={13084--13094},
  year={2024}
}

@inproceedings{zhang2025vicrop,
  title={{MLLMs} Know Where to Look: Training-free Perception of Small Visual Details with Multimodal {LLMs}},
  author={Zhang, Jiarui and Khayatkhoei, Mahyar and Chhikara, Prateek and Ilievski, Filip},
  booktitle={International Conference on Learning Representations},
  year={2025}
}

@article{zheng2025deepeyes,
  title={{DeepEyes}: Incentivizing ``Thinking with Images'' via Reinforcement Learning},
  author={Zheng, Ziwei and Yang, Michael and Hong, Jack and Zhao, Chenxiao and Xu, Guohai and Yang, Le and Shen, Chao and Yu, Xing},
  journal={arXiv preprint arXiv:2505.14362},
  year={2025}
}

@inproceedings{kamath2023whatsup,
  title={What's ``up'' with Vision-Language Models? {I}nvestigating Their Struggle with Spatial Reasoning},
  author={Kamath, Amita and Hessel, Jack and Chang, Kai-Wei},
  booktitle={Proceedings of the 2023 Conference on Empirical Methods in Natural Language Processing},
  pages={9161--9175},
  year={2023},
  publisher={Association for Computational Linguistics}
}

@inproceedings{chen2024spatialvlm,
  title={{SpatialVLM}: Endowing Vision-Language Models with Spatial Reasoning Capabilities},
  author={Chen, Boyuan and Xu, Zhuo and Kirmani, Sean and Ichter, Brian and Driess, Danny and Florence, Pete and Sadigh, Dorsa and Guibas, Leonidas and Xia, Fei},
  booktitle={Proceedings of the IEEE/CVF Conference on Computer Vision and Pattern Recognition},
  pages={14455--14465},
  year={2024}
}

@inproceedings{yang2025thinking,
  title={Thinking in Space: How Multimodal Large Language Models See, Remember, and Recall Spaces},
  author={Yang, Jihan and Yang, Shusheng and Gupta, Anjali W. and Han, Rilyn and Fei-Fei, Li and Xie, Saining},
  booktitle={Proceedings of the IEEE/CVF Conference on Computer Vision and Pattern Recognition},
  pages={10632--10643},
  year={2025}
}

@inproceedings{ma2025_3dsrbench,
  title={{3DSRBench}: A Comprehensive {3D} Spatial Reasoning Benchmark},
  author={Ma, Wufei and Chen, Haoyu and Zhang, Guofeng and Chou, Yu-Cheng and Chen, Jieneng and de Melo, Celso M. and Yuille, Alan},
  booktitle={Proceedings of the IEEE/CVF International Conference on Computer Vision},
  pages={6924--6934},
  year={2025}
}

@article{sunDisentangle2026,
  title={Disentangling {3D} Modeling from Spatial Reasoning},
  author={Sun, Haoze and Cui, Jiequan and Xu, Qingshan and Hong, Richang},
  journal={arXiv preprint arXiv:2608.05242},
  year={2026}
}

@article{zongTangram2026,
  title={{TangramSR}: Can Vision-Language Models Reason in Continuous Geometric Space?},
  author={Zong, Yikun and Tan, Cheston},
  journal={arXiv preprint arXiv:2602.05570},
  year={2026}
}

@inproceedings{goyal2017vqav2,
  title={Making the {V} in {VQA} Matter: Elevating the Role of Image Understanding in Visual Question Answering},
  author={Goyal, Yash and Khot, Tejas and Summers-Stay, Douglas and Batra, Dhruv and Parikh, Devi},
  booktitle={Proceedings of the IEEE Conference on Computer Vision and Pattern Recognition},
  pages={6325--6334},
  year={2017}
}

@inproceedings{chen2024mmstar,
  title={Are We on the Right Way for Evaluating Large Vision-Language Models?},
  author={Chen, Lin and Li, Jinsong and Dong, Xiaoyi and Zhang, Pan and Zang, Yuhang and Chen, Zehui and Duan, Haodong and Wang, Jiaqi and Qiao, Yu and Lin, Dahua and Zhao, Feng},
  booktitle={Advances in Neural Information Processing Systems},
  volume={37},
  year={2024}
}

@inproceedings{liu2024mmbench,
  title={{MMBench}: Is Your Multi-Modal Model an All-Around Player?},
  author={Liu, Yuan and Duan, Haodong and Zhang, Yuanhan and Li, Bo and Zhang, Songyang and Zhao, Wangbo and Yuan, Yike and Wang, Jiaqi and He, Conghui and Liu, Ziwei and Chen, Kai and Lin, Dahua},
  booktitle={Computer Vision -- ECCV 2024},
  series={Lecture Notes in Computer Science},
  volume={15064},
  pages={216--233},
  year={2024},
  publisher={Springer}
}

@inproceedings{zheng2024pride,
  title={Large Language Models Are Not Robust Multiple Choice Selectors},
  author={Zheng, Chujie and Zhou, Hao and Meng, Fandong and Zhou, Jie and Huang, Minlie},
  booktitle={International Conference on Learning Representations},
  year={2024}
}

@inproceedings{pezeshkpour2024order,
  title={Large Language Models Sensitivity to the Order of Options in Multiple-Choice Questions},
  author={Pezeshkpour, Pouya and Hruschka, Estevam},
  booktitle={Findings of the Association for Computational Linguistics: NAACL 2024},
  pages={2006--2017},
  year={2024},
  publisher={Association for Computational Linguistics}
}

@article{cameron2008cluster,
  title={Bootstrap-Based Improvements for Inference with Clustered Errors},
  author={Cameron, A. Colin and Gelbach, Jonah B. and Miller, Douglas L.},
  journal={The Review of Economics and Statistics},
  volume={90},
  number={3},
  pages={414--427},
  year={2008}
}

@article{goyalCap2026,
  title={Mind the Cap: Output-Budget Regimes Change the Measured Multilingual Reasoning Gap},
  author={Goyal, Ankit and Ray, Jaideep},
  journal={arXiv preprint arXiv:2608.04160},
  year={2026}
}

@article{xuSchema2026,
  title={What Breaks in Multi-Image Schema Application? {F}actorial Oracle Interventions Reveal an Instance-Information Bottleneck},
  author={Xu, Yiliu and Li, Xinjin and Ma, Yu},
  journal={arXiv preprint arXiv:2610.19611},
  year={2026}
}
\bibliographystyle{icml2027}

\clearpage
\appendix
\onecolumn
\setcounter{figure}{0}
\renewcommand{\thefigure}{A\arabic{figure}}
\setcounter{table}{0}
\renewcommand{\thetable}{S\arabic{table}}
\begingroup
\renewcommand{\clearpage}{}
\section{Data Provenance, Selection History, and Image Overlap}
\label{app:data}

\subsection{Dataset Slice and Cluster Structure}
ViewSpatial-Bench \citep{li2025} contains 5,712 questions spanning five spatial localization tasks. Our audit evaluates all items in its two MS-COCO \texttt{val2017} \citep{lin2014coco} tasks:
\begin{itemize}
\item \textbf{Camera-perspective object view orientation (\texttt{C-OVO}):} 996 four-choice questions across 996 unique physical images, asking for an object's facing orientation relative to the camera among eight discrete $45^\circ$-spaced directions.
\item \textbf{Person-perspective relative direction (\texttt{P-RD}):} 842 questions across 842 unique physical images (669 four-choice and 173 two-choice), asking for a target object's relative direction from an anchor person's facing perspective.
\end{itemize}
Together, the two-task panel contains 1,838 items drawn from 1,059 unique physical MS-COCO \texttt{val2017} images (779 physical images appear once in \texttt{C-OVO} and once in \texttt{P-RD}; 217 appear only in \texttt{C-OVO}; 63 appear only in \texttt{P-RD}). Every source image has maximum side length at most 640 pixels. All cluster-level statistical inference groups items by canonical physical image path.

\subsection{Historical Selection Construction (\texttt{Sel368}) and Control Split (\texttt{Ctrl200})}
To test cropping on difficult cases without adapting item selection to each new model, we froze a 368-item hard selection (\texttt{Sel368}: 208 \texttt{C-OVO} items denoted \texttt{Sel208} and 160 \texttt{P-RD} items; 326 unique image clusters) and a task-stratified 200-item control split (\texttt{Ctrl200}: 100 \texttt{C-OVO} items denoted \texttt{Ctrl100} and 100 \texttt{P-RD} items; 187 unique image clusters).

The \texttt{Sel368} panel was constructed from historical DeepSeek-V4.1-Flash outputs prior to the Qwen evaluations. Using five-fold image-grouped cross-validation, two $L_2$-regularized logistic regression models ($\lambda = 5.0$) predicted the probability of gain $P(\Delta_{\mathrm{Zoom}-S_1} = +1)$ and loss $P(\Delta_{\mathrm{Zoom}-S_1} = -1)$ from three first-pass features: log anchor box area (\texttt{log\_area}), a diagonal-orientation indicator (\texttt{is\_diag\_s1}), and \texttt{margin\_s1}, defined as the gap between the top two cosine similarities over each question's original candidate options (note that historical \texttt{Zoom} used to fit this selector is distinct from our re-executed paired $Z$ runs, and no ground-truth answer entered VLM inference). Items were ranked by out-of-fold expected utility $\hat{P}(+1) - \hat{P}(-1)$ with deterministic MD5 tie-breaking, and the top 20\% ($K=368$) formed \texttt{Sel368}. On \texttt{C-OVO}, because $\pm 45^\circ$ distractors are excluded, any exact $0^\circ$ prediction is uniquely closest to the ground truth; consequently, none of \texttt{Sel208}'s 184 top-tied items ($\texttt{margin\_s1} = 0$) could be exact first-pass hits, and the remaining 24 uniquely top-ranked items also missed exactness empirically, structurally enriching DeepSeek's $0/208$ first-pass \texttt{Exact8} rate. All inferences on \texttt{Sel368} and \texttt{Sel208} condition on this fixed panel; bootstrap intervals exclude selector re-fitting variance.

Across tasks, \texttt{Sel368} and \texttt{Ctrl200} share 28 physical images, whereas their \texttt{C-OVO} subsets \texttt{Sel208} and \texttt{Ctrl100} are strictly disjoint in both items and physical images (the remaining 688 \texttt{C-OVO} items form \texttt{Rest688}). Historical DeepSeek-V4.1-Flash first-pass records cover all 1,838 items, while its re-executed paired $R$/$Z$ runs cover 367 items in \texttt{Sel368} (missing \texttt{vs\_rd\_780}) and all 200 items in \texttt{Ctrl200} (567 paired items total); Qwen3.5-Flash (1,831 queried Stage-2 pairs after 7 invalid $S_1$ records) and Qwen2.5-VL-7B-Instruct cover all 1,838 items.

\section{Prompts, Image Processing, P-RD Solver, Coordinate Frames, and Provenance}
\label{app:prompts}

\subsection{Stage-1 and Stage-2 Prompts, Visual Processing, and Per-Model Configurations}
In Stage~1 ($S_1$), each model receives the unmarked original image (JPEG quality 92, bicubic resampling when downscaled) alongside the ViewSpatial-Bench question text with answer options removed, returning structured JSON with \texttt{anchor\_desc}, anchor bounding box (plus target box and coarse depth on \texttt{P-RD}), and initial camera-frame \texttt{viewing\_axis}.

In Stage~2, both parallel arms ($R$ and $Z$) omit the original question text and request \texttt{physical\_facing} using the exact same task-specific neutral prompt per item within every batch (verified byte-for-byte via SHA-256: 0 mismatches across 567 pairs / 466 distinct $R$ hashes in \texttt{P0-C}, 110 pairs / 104 distinct $R$ hashes in \texttt{B1}, and 1,831 pairs / 1,119 distinct $R$ hashes in \texttt{B2-Q}). Below are illustrative summaries; byte-exact S1 and S2 templates (preserving exact whitespace, punctuation, and newline conventions) are exported in \texttt{data/prompts\_exact.json} in the anonymized supplement:
\begin{itemize}
\item \textbf{\texttt{C-OVO} Stage-2 summary:} Inspects the \texttt{SUBJECT} marked by the green box (\texttt{<anchor\_desc>}), determines only \texttt{physical\_facing} in camera coordinates from visual cues (\emph{face/eyes/nose/gaze/chest/front of shoes vs back of head/back}), chooses strictly from the eight canonical camera-frame labels, and returns JSON \texttt{\{"physical\_facing": "..."\}}.
\item \textbf{\texttt{P-RD} Stage-2 summary:} Identical schema and label set, replacing \texttt{SUBJECT} with \texttt{ANCHOR} and querying the anchor person's \texttt{physical\_facing} from visual cues (\emph{face/eyes/chest/front of shoes vs back of head/back/backpack}).
\end{itemize}
One formatting difference exists across historical cloud scripts: the standalone \texttt{P0-C} script joins S2 lines with \texttt{\textbackslash n}, whereas the shared cloud library (\texttt{B1}, \texttt{B2-Q}) and local 7B runner concatenate lines without embedded newlines. Within every batch, $R$ and $Z$ execute the identical runner (0 within-batch SHA-256 mismatches), while across \texttt{P0-C} and \texttt{B1} on 60 distinct overlapping questions (120 matched item--arm records), cross-script hash matches are 0/120 solely due to that newline join difference.

For $R$, the green box is drawn directly on the full image (with 5\% box padding and stroke width $\max(2, \mathrm{round}(\min(W,H)/180))$) and downscaled only if $\max(W, H)$ exceeds the outer wrapper's \texttt{max\_side} cap (Table~\ref{tab:app_configs}); because MS-COCO images satisfy $\max(W, H) \le 640$, our outer wrapper applies no downscaling before each model's internal vision processor. For $Z$, the anchor bounding box $(x_1, y_1, x_2, y_2)$ with width $w_b = x_2 - x_1$ and height $h_b = y_2 - y_1$ is padded by
\[
\mathrm{pad}_x = \max\!\bigl(\lfloor 0.6 w_b \rfloor,\; \lfloor 0.08 W \rfloor\bigr),
\qquad
\mathrm{pad}_y = \max\!\bigl(\lfloor 0.6 h_b \rfloor,\; \lfloor 0.08 H \rfloor\bigr),
\]
clamped to $[0, W] \times [0, H]$, cropped, bicubic-resized to longest side 768\,px, overlaid with the green anchor box (3\,px stroke with 5\% box padding on \texttt{C-OVO}; 4\,px stroke without extra 5\% padding on \texttt{P-RD}), and JPEG-encoded at quality 90 (matching $R$). Cropping, resampling, context removal, and stroke rendering together constitute the composite visual-input shift between $R$ and $Z$. Table~\ref{tab:app_configs} summarizes verified S1 and S2 configurations, separating script defaults from cache-confirmed per-call metadata.

\begin{table*}[ht]
\caption{Verified Stage-1 and Stage-2 model, resolution, token-cap, and provenance configurations, separating script defaults from cache-confirmed per-call records.}
\label{tab:app_configs}
\centering\scriptsize
\setlength{\tabcolsep}{2.4pt}
\begin{tabular}{lllll}
\toprule
Model & Scope \& Cached S2 Calls & S1 Caps (Side/Tok) & S2 Caps ($R$/$Z$/Tok) & Decoding \& Timestamps\\
\midrule
DeepSeek-V4.1-Flash & Hist.\ S1: 1,838; \texttt{P0-C}: 1,702 (1,134 $R$/$Z$ & \texttt{C-OVO}: 768 / 160$^\dagger$ & 768 / 768 / 200 & S2 \texttt{temp=0}, \texttt{thinking=false}; \texttt{fp=None}\\
 & = 567 pairs + 568 $S_{1,\mathrm{hi}}$); \texttt{B1}: 220 (110 pr.) & \texttt{P-RD}: 1,024 / 240$^\dagger$ & 1,024 / 768 / 260 & \texttt{P0-C}: 0/1,702 \texttt{ts\_utc}; \texttt{B1}: 220/220 \texttt{ts\_utc}\\
Qwen3.5-Flash & Hist.\ S1: 1,838; \texttt{B2-Q}: 3,662 (1,831 pr., & \texttt{C-OVO}: 768 / 160$^\dagger$ & 768 / 768 / 200 (1,980) & \texttt{temp=0}, \texttt{thinking=false} (cache-confirmed)\\
 & 7 unqueried inv.\ S1; 18 length cap) & \texttt{P-RD}: 1,024 / 240$^\dagger$ & 1,024 / 768 / 260 (1,682) & 3,662/3,662 \texttt{ts\_utc}; provider \texttt{fp="unknown"}\\
Qwen2.5-VL-7B (\texttt{v2}) & 1,838 pairs; 3,676 resp.\ (100\% JSON; & \texttt{C-OVO}: 768 / 200 & 768 / 768 / 200 & Greedy (\texttt{do\_sample=False}), \texttt{bf16}, SDPA,\\
 & 1,782 geometrically scoreable) & \texttt{P-RD}: 1,024 / 240 & 768 / 768 / 200 & rev.\ \texttt{cc594898} (32/32 deterministic re-run)\\
\bottomrule
\end{tabular}

\smallskip
\begin{minipage}{0.98\linewidth}\footnotesize
\textit{Notes:} $^\dagger$Historical cloud Stage-1 token/side caps reflect verified source-script defaults (per-call request flags were not persisted in historical S1 JSONL logs); \texttt{B1} and \texttt{B2-Q} Stage-2 flags and client UTC timestamps (\texttt{ts\_utc}) are cache-confirmed on every call (\texttt{P0-C} JSONL omitted request-flag and \texttt{ts\_utc} columns; $S_{1,\mathrm{hi}}$ used 1,536\,px / 512 tokens). Because MS-COCO images are $\le 640$\,px, outer wrappers never downscaled $R$. Local 7B (\texttt{v2}) ran on one NVIDIA A100-SXM4-80GB GPU (79.25\,GiB VRAM, peak 15.65\,GiB), PyTorch \texttt{2.14.1+cu130}, Transformers \texttt{5.24.1}, seed 42, runtime-resolved Hugging Face revision \texttt{cc594898137f460bfe9f0759e9844b3ce807cfb5} (\texttt{v1} did not log a hub hash).
\end{minipage}
\end{table*}

\subsection{Deterministic \texttt{P-RD} Geometric Solver, Two-Choice Mapping, and Degeneracy}
Keeping a fixed deterministic solver separates geometric projection from upstream visual perception \citep{sunDisentangle2026}. On \texttt{P-RD}, Stage~1 supplies normalized $0$--$1000$ anchor and target bounding boxes $\mathbf{b}_a = [x_1^a, y_1^a, x_2^a, y_2^a]$ and $\mathbf{b}_t = [x_1^t, y_1^t, x_2^t, y_2^t]$ (for local 7B \texttt{v2}, raw processor-grid pixel boxes are normalized by $(W_{\mathrm{proc}}, H_{\mathrm{proc}})$ into $[0, 1000]$ before entering this solver), a coarse depth label, and initial \texttt{viewing\_axis} (Stage~2 updates only \texttt{physical\_facing}). Converting horizontal centers to a $0$--$100$ scale, $a_x = (x_1^a + x_2^a)/20$ and $t_x = (x_1^t + x_2^t)/20$, the solver forms $(\Delta x, \Delta z)$ with
\[
\Delta x = \frac{t_x - a_x}{50},
\qquad
\Delta z \in \{-1.2,\, -0.5,\, 0.0,\, +0.5,\, +1.2\}
\]
for \texttt{much\_closer}, \texttt{slightly\_closer}, \texttt{same\_depth}, \texttt{slightly\_farther}, and \texttt{much\_farther}. Mapping \texttt{physical\_facing} to unit vector $(f_x, f_z)$ (\texttt{away\_from\_camera} $= (0,1)$, \texttt{toward\_camera} $= (0,-1)$, \texttt{camera\_right} $= (1,0)$, \texttt{camera\_left} $= (-1,0)$, diagonals $(\pm\sqrt{0.5}, \pm\sqrt{0.5})$), egocentric forward and right projections are
\[
s_a = f_x \Delta x + f_z \Delta z,
\qquad
s_r = f_z \Delta x - f_x \Delta z.
\]
Each candidate option label $\ell$ provided by the question maps to an egocentric unit vector $\mathbf{u}(\ell)$ (\texttt{front} $=(1,0)$, \texttt{back} $=(-1,0)$, \texttt{right} $=(0,1)$, \texttt{left} $=(0,-1)$, diagonals $(\pm\sqrt{0.5}, \pm\sqrt{0.5})$) scored by $\mathrm{sim}(\ell) = s_a u_a(\ell) + s_r u_r(\ell)$, handling both the 669 four-choice and 173 two-choice items identically (e.g., \texttt{left} vs.\ \texttt{right} via $\mathrm{sign}(s_r)$). Options within $10^{-9}$ of $\max_\ell \mathrm{sim}(\ell)$ form the tie set (\texttt{Orig} picks the first tied option in frozen order; \texttt{OrigU} awards $1/|\text{tie set}|$).

\paragraph{Zero-vector degeneracy and real anonymized example.}
Whenever $\sqrt{\Delta x^2 + \Delta z^2} < 10^{-9}$, the solver marks \texttt{valid = False}, \texttt{degenerate\_vec = True}, and scores $0$; falling back to $S_1$ remains degenerate (score $0$ across $S_1, R, Z$). On 7B (\texttt{v2}), all 1,838 Stage-2 pairs (3,676 responses) pass strict JSON validation, while 1,782/1,838 ($996$ \texttt{C-OVO} + $786$ \texttt{P-RD}) are geometrically scoreable and 56 \texttt{P-RD} items trigger zero-vector degeneracy (thus scorer validity flags should not be conflated with JSON compliance). In one anonymized 7B \texttt{P-RD} record, processor-grid normalization yielded identical $0$--$1000$ boxes $\mathbf{b}_a = \mathbf{b}_t = [228.26, 10.50, 847.83, 985.29]$ with \texttt{target\_depth = "same\_depth"}, giving $\Delta x = \Delta z = 0$.

\subsection{Coordinate-Frame Audit and Inter-Model Agreement Proxy}
In \texttt{v1}, 7B's first-pass boxes were mistakenly read as $0$--$1000$ coordinates instead of processor grid pixels $(W_{\mathrm{proc}}, H_{\mathrm{proc}}) = (\mathrm{grid\_w}\times 14, \mathrm{grid\_h}\times 14)$ from \texttt{image\_grid\_thw} (patch size 14, merge size 2). Because ViewSpatial-Bench omits human anchor boxes, we built an \emph{inter-model localization agreement proxy} using historical DeepSeek and Flash first-pass boxes (both cover all 1,838 items in Stage~1): whenever their mutual $\mathrm{IoU} \ge \tau$, their midpoint box formed $\mathbf{b}_{\mathrm{ref}}$; center coverage tested whether $\mathbf{b}_{\mathrm{ref}}$'s center fell inside 7B's padded crop, and IoU compared 7B's box to $\mathbf{b}_{\mathrm{ref}}$. This proxy detects scale mismatch rather than shared cloud-model bias. Re-normalizing by $(W_{\mathrm{proc}}, H_{\mathrm{proc}})$ in \texttt{v2} (clipping 5 anchor and 2 target boxes) raised agreement across all cutoffs: $\tau = 0.50$ ($n=1{,}784$): median IoU $0.041 \to 0.960$, coverage $736$ ($41.3\%$) $\to 1{,}737$ ($97.4\%$); $\tau = 0.75$ ($n=1{,}716$): median IoU $0.042 \to 0.962$, coverage $707$ ($41.2\%$) $\to 1{,}674$ ($97.6\%$); $\tau = 0.90$ ($n=1{,}510$): median IoU $0.051 \to 0.966$, coverage $650$ ($43.0\%$) $\to 1{,}476$ ($97.7\%$). The $+10.23$\,pp version shift in $\Delta(Z,R)$ is evaluated across all 1,838 items (not only the 1,716 proxy subset); all 3,676 Stage-2 input hashes changed from \texttt{v1}.

\begin{figure*}[ht]
\centering
\includegraphics[width=\textwidth]{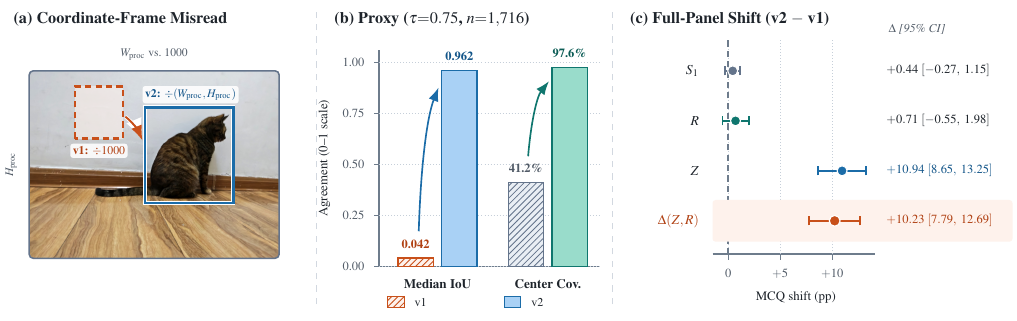}
\caption{Coordinate-frame alignment audit for Qwen2.5-VL-7B (\texttt{v1} vs.\ \texttt{v2}). (a) Illustrative schematic of processor-grid pixels ($W_{\mathrm{proc}}, H_{\mathrm{proc}}$) misread as $0$--$1000$ in \texttt{v1}, producing an off-target crop that \texttt{v2} corrects. (b) Primary inter-model agreement proxy at $\tau=0.75$ ($n=1{,}716$; DeepSeek and Flash historical $S_1$ boxes agreeing at $\mathrm{IoU} \ge \tau$, not human ground truth); sensitivity cutoffs yield matching jumps ($\tau=0.50, n=1{,}784$: median IoU $0.041\to 0.960$, coverage $41.3\%\to 97.4\%$; $\tau=0.90, n=1{,}510$: $0.051\to 0.966$, $43.0\%\to 97.7\%$). (c) Joint implementation shift (\texttt{v2} minus \texttt{v1}) evaluated across the full 1,838-item denominator ($\Delta(Z,R)$ shifts $+10.23$\,pp, $p = 1.74\times 10^{-15}$).}
\label{fig:coord_qa}
\end{figure*}

\section{Scoring Combinatorics, FSD Identity, and Statistical Inference}
\label{app:scoring_math}

\subsection{Complete Enumeration of \texttt{U35} and \texttt{U10} Weights}
Setting $g = 0$ and prediction $j = d \in \{0,1,2,3,4\}$ by dihedral symmetry of $\mathbb{Z}_8$, Table~\ref{tab:app_weights} enumerates the exact distractor-triple counts yielding outright wins (credit $1$) and two-way ties (credit $1/2$) under \texttt{U35} ($\binom{7}{3}=35$ triples from $\{1,\dots,7\}$) and \texttt{U10} ($\binom{5}{3}=10$ non-adjacent triples from $\{2,3,4,5,6\}$). No three-way or four-way ties with $0$ occur on $\mathbb{Z}_8$ because at most one direction other than $0$ lies at distance $d$ from $j=d$ (twin $2d \bmod 8$). Section~\ref{sec:proto_scoring} works through a concrete single-item example ($g=0^\circ, R=90^\circ, Z=45^\circ$, options $(0^\circ,90^\circ,180^\circ,270^\circ)$) yielding $G_{\text{item}} = +\frac{41}{140}$.

\begin{table}[ht]
\caption{Exact combinatorial derivation of expected four-choice credit weights under \texttt{U35} and \texttt{U10} with uniform tie-breaking.}
\label{tab:app_weights}
\centering\small
\setlength{\tabcolsep}{4.5pt}
\begin{tabular}{rrccccccc}
\toprule
$d$ & Error & Strictly Closer & Twin & \texttt{U35} Win/Tie & $w^{\mathrm{U35}}$ & \texttt{U10} Win/Tie & $w^{\mathrm{U10}}$ & $w^{\mathrm{U10}} - w^{\mathrm{U35}}$\\
\midrule
0 & $0^\circ$   & $\emptyset$       & $\emptyset$ & 35 / 0 & $1$           & 10 / 0 & $1$            & $0$\\
1 & $45^\circ$  & $\{1\}$           & $\{2\}$     & 10 / 10 & $3/7$        & 4 / 6  & $7/10$         & $+19/70$\\
2 & $90^\circ$  & $\{1,2,3\}$       & $\{4\}$     & 1 / 3  & $1/14$        & 0 / 1  & $1/20$         & $-3/140$\\
3 & $135^\circ$ & $\{1,2,3,4,5\}$   & $\{6\}$     & 0 / 0  & $0$           & 0 / 0  & $0$            & $0$\\
4 & $180^\circ$ & $\{1,\dots,7\}$   & $\emptyset$ & 0 / 0  & $0$           & 0 / 0  & $0$            & $0$\\
\bottomrule
\end{tabular}
\end{table}

\subsection{First-Order Stochastic Dominance Identity for Error-Only Rules}
Let $\mathcal{V} \subseteq \{1,\dots,N\}$ be the common set of items with valid directions in both $R$ and $Z$ (with direction-missing items scoring $0$ in both arms under \texttt{Regime P}), and define the empirical error CDF on $\mathcal{V}$ as $F_a(t) = \frac{1}{|\mathcal{V}|}\sum_{i\in\mathcal{V}} \mathbb{I}[e_i(a) \le t]$ for $t \in \{0^\circ, 45^\circ, 90^\circ, 135^\circ, 180^\circ\}$. For any shared non-increasing rule $s:\{0^\circ,45^\circ,90^\circ,135^\circ,180^\circ\} \to [0,1]$ depending \emph{only} on circular error with $s(180^\circ)=0$ (\texttt{Exact8}, \texttt{U35}, \texttt{U10}, excluding option-dependent \texttt{Orig}/\texttt{OrigU}), summation by parts gives
\begin{equation}
\Delta_s(Z, R) \;=\; 100 \cdot \frac{|\mathcal{V}|}{N} \sum_{t \in \{0^\circ, 45^\circ, 90^\circ, 135^\circ\}} \bigl[s(t) - s(t + 45^\circ)\bigr]\bigl(F_Z(t) - F_R(t)\bigr).
\label{eq:fsd}
\end{equation}
When $F_Z(t) - F_R(t) \ge 0$ across all four thresholds---as on DeepSeek \texttt{Sel208} ($[+13.94, +5.77, +2.88, +0.96]$\,pp) and 7B \texttt{Full996} ($[+1.10, +6.12, +4.72, +0.30]$\,pp)---every error-only monotone rule yields $\Delta_s(Z,R) \ge 0$ and differs only in magnitude. When $F_Z(t) - F_R(t)$ changes sign---as on 7B \texttt{Sel208} ($[-1.44, +11.06, +8.65, +0.48]$\,pp)---monotone rules can reverse sign depending on their weight increments $s(t) - s(t+45^\circ)$.

\subsection{Failure Regimes, Algebraic Scaling Scope, and Exact Integer DP Support}
Our pipeline evaluates five failure regimes: \texttt{Regime P} (paired common fallback to valid $S_1$, else $0$); \texttt{Regime F} (identical to \texttt{P} when no raw files are missing); \texttt{Regime C} (complete-case valid $R\&Z$ pairs); \texttt{Regime I} (independent per-arm fallback); and \texttt{Regime M} (parse failure scored as $0$). Because \texttt{P} assigns $y_i(Z)=y_i(R)$ outside the complete-case set $C$ of size $N_C$, common-denominator score contrasts scale by total item count $N_P$: $\Delta_P = (N_C/N_P)\Delta_C$ and $G_P = (N_C/N_P) G_C$. For \texttt{MCE}, valid fallback items likewise set $R = Z = S_1$ and contribute $e_i(R) - e_i(Z) = 0$ to the numerator, while double-zero items without a valid $S_1$ direction are excluded from both arm means. Letting $N_{V,P}$ denote the valid-direction count under \texttt{P}, the \emph{MCE improvement} (difference) therefore satisfies
\[
\mathrm{MCE}_P(R) - \mathrm{MCE}_P(Z) \;=\; \frac{N_C}{N_{V,P}}\bigl(\mathrm{MCE}_C(R) - \mathrm{MCE}_C(Z)\bigr),
\]
yielding $811/990 \times 1.554^\circ = 1.273^\circ$ ($1.27^\circ$) on Flash \texttt{Full996} and $155/206 \times 4.065^\circ = 3.058^\circ$ ($3.06^\circ$) on Flash \texttt{Sel208}; individual arm \texttt{MCE} means do not obey this ratio because fallback $S_1$ errors enter the arm averages.

Exact $p$-values use two-sided cluster sign-flip DP assuming sign symmetry of non-zero cluster differences under the null. Scaling $w^{\mathrm{U10}} - w^{\mathrm{U35}}$ by $140$ yields single-arm integers $\{0, +38, -3\}$, paired $Z - R$ per-item support $\{-41, -38, -3, 0, +3, +38, +41\}$ ($\pm 41$ from $90^\circ \leftrightarrow 45^\circ$), and same-item cross-model support in $[-82, +82]$. Bootstrap intervals use seed 42 image-cluster resampling \citep{cameron2008cluster} with 10,000 draws in Section~\ref{sec:comparator} and 20,000 in Section~\ref{sec:scoring}, while angular error remains defined over discrete eight-way labels rather than continuous geometric space \citep{zongTangram2026}. Multiplicity families stay separate: (i) two-endpoint Holm ($m=2$) per Qwen study in Table~\ref{tab:fixed}; (ii) \texttt{Family V} ($m=3$) on Flash \texttt{Full996}, DeepSeek \texttt{Sel208}, DeepSeek \texttt{Ctrl100}; and (iii) \texttt{Family W1-H} ($m=6$, named \texttt{Family H} in locked \texttt{Protocol C}) across \texttt{Sel208} and \texttt{Ctrl100}.

\section{Extended Paired and Scoring Sensitivity Results}
\label{app:extended}

Tables~\ref{tab:bridge}--\ref{tab:app_7b_matrix} report the complete 7B \texttt{Full996} comparator and scoring bridge, ten-stratum protocol deltas and decompositions, tie-aware rankings, cross-model contrasts, and 7B transition matrix, followed by control, parsing, and option-structure details below.

\begin{table}[ht]
\caption{Comparator and scoring bridge on the same 996 \texttt{C-OVO} items for Qwen2.5-VL-7B (\texttt{v2}, 100\% valid). Positive favors $Z$ (\texttt{MCE} $\downarrow$: $\mathrm{MCE}(\text{base}) - \mathrm{MCE}(Z)$).}
\label{tab:bridge}
\centering\small
\setlength{\tabcolsep}{4.5pt}
\begin{tabular}{lrrr}
\toprule
Contrast & Orig (pp) & Exact8 (pp) & MCE $\downarrow$ ($^\circ$)\\
\midrule
$Z$ vs.\ $R$ & $+4.92$ & $+1.10$ & $+5.51$\\
$Z$ vs.\ $S_1$ & $-0.50$ & $-2.71$ & $-3.66$\\
\bottomrule
\end{tabular}

\smallskip
\begin{minipage}{0.98\linewidth}\footnotesize
\textit{Notes:} Hits ($S_1/R/Z$): \texttt{Orig} $672/618/667$, \texttt{Exact8} $385/347/358$ (\texttt{Orig}$-$\texttt{Exact8} gap: $38/996=+3.82$\,pp, 95\% CI $[1.71, 5.92]$, $p=5.98\!\times\!10^{-4}$ on $Z{-}R$; $22/996=+2.21$\,pp on $Z{-}S_1$). Against $R$: \texttt{Orig} $p=5.57\!\times\!10^{-6}$, \texttt{Exact8} $p=0.2543$, \texttt{MCE} $p=1.77\!\times\!10^{-7}$. Against $S_1$: \texttt{Orig} $p=0.7598$ (W/L $83/88$), \texttt{Exact8} $p=0.0340$, \texttt{MCE} $p=0.0044$ ($3.66^\circ$ higher error). $-0.50$\,pp covers \texttt{C-OVO} ($996$); $-0.49$\,pp ($p=0.6805$) in Section~\ref{sec:comparator} covers all $1{,}838$ items.
\end{minipage}
\end{table}

\begin{table*}[ht]
\caption{Complete \texttt{C-OVO} protocol deltas ($\Delta(Z,R)$) and path-specific four-term decomposition of $D = \Delta_{\mathrm{Orig}} - \Delta_{\mathrm{Exact8}} = T_1 + T_2 + G + T_4$ across all ten model-stratum combinations (\texttt{Regime P}, percentage points).}
\label{tab:app_decomp}
\centering\scriptsize
\setlength{\tabcolsep}{1.8pt}
\begin{tabular*}{\linewidth}{@{\extracolsep{\fill}}llrrrrrrrrrrrr@{}}
\toprule
Model & Stratum & $N$ & $\Delta$Ex8 & $\Delta$U35 & $\Delta$U10 & $\Delta$Orig & $\Delta n_{45/90}$ & $T_1$ & $T_2$ & $T_3{=}G$ & $T_4$ & $D$ & Raw $p$ ($G$)\\
\midrule
DeepSeek-V4.1 & \texttt{Sel208} & 208 & $+13.94$ & $+10.23$ & $+8.08$ & $+7.21$ & $-17/-6$ & $-2.64$ & $+1.78$ & $-2.157$ & $-3.71$ & $-6.73$ & 0.0137\\
DeepSeek-V4.1 & \texttt{Ctrl100} & 100 & $0.00$ & $-0.07$ & $-0.05$ & $0.00$ & $+0/-1$ & $0.00$ & $+0.05$ & $+0.021$ & $-0.07$ & $0.00$ & 1.0000\\
Qwen3.5-Flash & \texttt{Full996} & 996 & $+0.90$ & $+1.03$ & $+1.15$ & $+1.20$ & $+4/-6$ & $+0.10$ & $-0.05$ & $+0.122$ & $+0.13$ & $+0.30$ & 0.5757\\
Qwen3.5-Flash & \texttt{Sel208} & 208 & $+2.88$ & $+2.64$ & $+2.52$ & $+2.40$ & $-1/-1$ & $+0.24$ & $-0.36$ & $-0.120$ & $-0.24$ & $-0.48$ & 0.9504\\
Qwen3.5-Flash & \texttt{Ctrl100} & 100 & $+1.00$ & $+1.43$ & $+1.70$ & $+3.00$ & $+1/+0$ & $-0.50$ & $+1.80$ & $+0.271$ & $+0.43$ & $+2.00$ & 0.9219\\
Qwen3.5-Flash & \texttt{Rest688} & 688 & $+0.29$ & $+0.49$ & $+0.66$ & $+0.58$ & $+4/-5$ & $+0.15$ & $-0.23$ & $+0.173$ & $+0.20$ & $+0.29$ & 0.4818\\
Qwen2.5-VL-7B & \texttt{Full996} & 996 & $+1.10$ & $+3.16$ & $+4.55$ & $+4.92$ & $+50/-14$ & $+0.30$ & $+0.07$ & $+1.393$ & $+2.05$ & $+3.82$ & $7.40\!\times\!10^{-5}$\\
Qwen2.5-VL-7B & \texttt{Sel208} & 208 & $-1.44$ & $+3.74$ & $+7.19$ & $+5.77$ & $+26/-5$ & $+0.96$ & $-2.38$ & $+3.444$ & $+5.19$ & $+7.21$ & $9.05\!\times\!10^{-5}$\\
Qwen2.5-VL-7B & \texttt{Ctrl100} & 100 & $+5.00$ & $+3.21$ & $+2.15$ & $+3.00$ & $-4/-1$ & $+1.00$ & $-0.15$ & $-1.064$ & $-1.79$ & $-2.00$ & 0.3320\\
Qwen2.5-VL-7B & \texttt{Rest688} & 688 & $+1.31$ & $+2.97$ & $+4.10$ & $+4.94$ & $+28/-8$ & $0.00$ & $+0.84$ & $+1.130$ & $+1.66$ & $+3.63$ & 0.0067\\
\bottomrule
\end{tabular*}

\smallskip
\begin{minipage}{\linewidth}\footnotesize
\textit{Notes:} Along the fixed path $\mathrm{Orig} \to \mathrm{OrigU} \to \mathrm{U10} \to \mathrm{U35} \to \mathrm{Exact8}$, $T_1 = \Delta_{\mathrm{Orig}} - \Delta_{\mathrm{OrigU}}$, $T_2 = \Delta_{\mathrm{OrigU}} - \Delta_{\mathrm{U10}}$, $T_3 = G = \Delta_{\mathrm{U10}} - \Delta_{\mathrm{U35}}$, and $T_4 = \Delta_{\mathrm{U35}} - \Delta_{\mathrm{Exact8}}$. Every row satisfies $T_1 + T_2 + G + T_4 = D$ to floating-point precision ($<10^{-14}$). Raw $p$-values for $G$ come from exact $\times 140$-scaled two-sided cluster sign-flip DP.
\end{minipage}
\end{table*}

\begin{table*}[ht]
\caption{C-OVO missingness audit and exploratory three-arm action rankings ($S_1$, $R$, $Z$) across eight selected model-stratum slices (\texttt{Regime P}; ties within $10^{-10}$ rendered with $=$).}
\label{tab:app_ranking}
\centering\scriptsize
\setlength{\tabcolsep}{3.0pt}
\begin{tabular}{llrrllllll}
\toprule
Model & Stratum & $N$ & Valid $R\&Z$ & Exact8 & Orig & OrigU & U35 & U10 & MCE\\
\midrule
DeepSeek-V4.1 & \texttt{Sel208} & 208 & 208 (100.0\%) & $Z > R > S_1$ & $Z > R > S_1$ & $Z > R > S_1$ & $Z > R > S_1$ & $Z > R > S_1$ & $Z > R > S_1$\\
DeepSeek-V4.1 & \texttt{Ctrl100} & 100 & 100 (100.0\%) & $S_1 > R = Z$ & $S_1 > R = Z$ & $S_1 > R = Z$ & $S_1 > R > Z$ & $S_1 > R > Z$ & $S_1 > R > Z$\\
Qwen3.5-Flash & \texttt{Full996} & 996 & 811 (81.4\%) & $Z > S_1 > R$ & $Z > S_1 = R$ & $Z > S_1 > R$ & $Z > S_1 > R$ & $Z > S_1 > R$ & $Z > S_1 > R$\\
Qwen3.5-Flash & \texttt{Sel208} & 208 & 155 (74.5\%) & $Z > S_1 > R$ & $Z > R > S_1$ & $Z > R > S_1$ & $Z > S_1 > R$ & $Z > R > S_1$ & $Z > R > S_1$\\
Qwen3.5-Flash & \texttt{Ctrl100} & 100 & 83 (83.0\%) & $Z > R > S_1$ & $Z > S_1 = R$ & $Z > S_1 > R$ & $Z > R > S_1$ & $Z > S_1 > R$ & $Z > S_1 > R$\\
Qwen2.5-VL-7B & \texttt{Full996} & 996 & 996 (100.0\%) & $S_1 > Z > R$ & $S_1 > Z > R$ & $S_1 > Z > R$ & $S_1 > Z > R$ & $S_1 > Z > R$ & $S_1 > Z > R$\\
Qwen2.5-VL-7B & \texttt{Sel208} & 208 & 208 (100.0\%) & $S_1 > R > Z$ & $Z > S_1 > R$ & $S_1 > Z > R$ & $S_1 > Z > R$ & $S_1 > Z > R$ & $S_1 > Z > R$\\
Qwen2.5-VL-7B & \texttt{Ctrl100} & 100 & 100 (100.0\%) & $S_1 = Z > R$ & $S_1 > Z > R$ & $S_1 > Z > R$ & $S_1 > Z > R$ & $S_1 > Z > R$ & $S_1 > Z > R$\\
\bottomrule
\end{tabular}

\smallskip
\begin{minipage}{0.98\linewidth}\footnotesize
\textit{Notes:} Rankings are computed from unrounded three-arm scores across the eight main and control slices (omitting the two \texttt{Rest688} complement rows shown in Table~\ref{tab:app_decomp}); exact ties are denoted by $=$ (six cells total, including Qwen3.5-Flash \texttt{Full996} \texttt{Orig} where $S_1 = R = 763/996$). For MCE, higher rank denotes lower discrete circular error. On Qwen2.5-VL-7B \texttt{Sel208}, Exact8 orders $S_1(12.98\%) > R(12.50\%) > Z(11.06\%)$, Orig orders $Z(42.31\%) > S_1(40.87\%) > R(36.54\%)$, and OrigU, U35, U10, and MCE all order $S_1 > Z > R$; switching only tie-breaking from Orig to OrigU moves $\Delta(Z,S_1)$ from $+1.44$\,pp to $-2.40$\,pp (unrounded tie-order contrast $T_1(Z,S_1) = 800/208 = +3.85$\,pp).
\end{minipage}
\end{table*}

\begin{table*}[ht]
\caption{Complete same-item cross-model contrasts in $G$ (\texttt{Family W1-H}, Holm $m=6$, \texttt{Regime P}) alongside complete-case strict three-model intersection checks (\texttt{Regime C}, $N=155$ on \texttt{Sel208} and $N=83$ on \texttt{Ctrl100}) and the exploratory \texttt{Full996} contrast.}
\label{tab:app_contrasts}
\centering\footnotesize
\setlength{\tabcolsep}{3pt}
\begin{tabular*}{\linewidth}{@{\extracolsep{\fill}}lllrrrrr@{}}
\toprule
ID / Check & Stratum & Contrast ($A - B$) & $N$ & $G_A - G_B$ [95\% CI] & Raw $p$ & Holm $p$ & Sig.\\
\midrule
W1-H1 & \texttt{Sel208} & DeepSeek-V4.1 $-$ Qwen3.5-Flash & 208 & $-2.036\ [-4.207, 0.113]$ & 0.0718 & 0.2874 & No\\
W1-H2 & \texttt{Sel208} & DeepSeek-V4.1 $-$ Qwen2.5-VL-7B & 208 & $-5.601\ [-8.032, -3.201]$ & $8.80\!\times\!10^{-6}$ & $5.28\!\times\!10^{-5}$ & Yes\\
W1-H3 & \texttt{Sel208} & Qwen3.5-Flash $-$ Qwen2.5-VL-7B & 208 & $-3.565\ [-5.635, -1.525]$ & 0.00093 & 0.0047 & Yes\\
W1-H4 & \texttt{Ctrl100} & DeepSeek-V4.1 $-$ Qwen3.5-Flash & 100 & $-0.250\ [-2.486, 1.943]$ & 0.9426 & 0.9545 & No\\
W1-H5 & \texttt{Ctrl100} & DeepSeek-V4.1 $-$ Qwen2.5-VL-7B & 100 & $+1.086\ [-0.900, 3.071]$ & 0.3728 & 0.9545 & No\\
W1-H6 & \texttt{Ctrl100} & Qwen3.5-Flash $-$ Qwen2.5-VL-7B & 100 & $+1.336\ [-0.858, 3.593]$ & 0.3182 & 0.9545 & No\\
Strict-3 & \texttt{Sel208} & DeepSeek-V4.1 $-$ Qwen3.5-Flash & 155 & $-1.521\ [-4.244, 1.134]$ & 0.2966 & --- & ---\\
Strict-3 & \texttt{Sel208} & DeepSeek-V4.1 $-$ Qwen2.5-VL-7B & 155 & $-5.442\ [-8.327, -2.585]$ & 0.00030 & --- & ---\\
Strict-3 & \texttt{Sel208} & Qwen3.5-Flash $-$ Qwen2.5-VL-7B & 155 & $-3.922\ [-6.512, -1.387]$ & 0.0035 & --- & ---\\
Strict-3 & \texttt{Ctrl100} & DeepSeek-V4.1 $-$ Qwen3.5-Flash & 83 & $-0.275\ [-2.917, 2.117]$ & 0.9844 & --- & ---\\
Strict-3 & \texttt{Ctrl100} & DeepSeek-V4.1 $-$ Qwen2.5-VL-7B & 83 & $+1.033\ [-0.955, 3.046]$ & 0.3457 & --- & ---\\
Strict-3 & \texttt{Ctrl100} & Qwen3.5-Flash $-$ Qwen2.5-VL-7B & 83 & $+1.308\ [-1.059, 3.924]$ & 0.3926 & --- & ---\\
Expl. & \texttt{Full996} & Qwen3.5-Flash $-$ Qwen2.5-VL-7B & 996 & $-1.271\ [-2.100, -0.450]$ & 0.0027 & --- & ---\\
\bottomrule
\end{tabular*}

\smallskip
\begin{minipage}{\linewidth}\footnotesize
\textit{Notes:} \texttt{Family W1-H} (\texttt{W1-H1}--\texttt{W1-H6}, Holm $m=6$) corresponds to \texttt{Family H} in locked \texttt{Protocol C}. Strict-3 rows restrict to items where all three models produced valid raw outputs in both $R$ and $Z$ (all missing items originate from Qwen3.5-Flash: 53 on \texttt{Sel208}, 17 on \texttt{Ctrl100}). Within \texttt{Sel208} strict-3 ($N=155$), individual model $G$ values are $-1.682$\,pp (DeepSeek), $-0.161$\,pp (Flash), and $+3.760$\,pp (7B). All CIs use 20,000 image-cluster bootstrap draws conditioned on the fixed item sets.
\end{minipage}
\end{table*}

\begin{table}[ht]
\caption{Complete $5 \times 5$ circular-error transition matrix ($R$ rows $\to$ $Z$ columns) on Qwen2.5-VL-7B-Instruct \texttt{Full996} ($N=996$, 100\% valid pairs).}
\label{tab:app_7b_matrix}
\centering\small
\setlength{\tabcolsep}{4.5pt}
\begin{tabular}{lrrrrrr}
\toprule
$R \setminus Z$ & $0^\circ$ & $45^\circ$ & $90^\circ$ & $135^\circ$ & $180^\circ$ & $n_e(R)$\\
\midrule
$0^\circ$ & 314 & 26 & 6 & 1 & 0 & 347\\
$45^\circ$ & 27 & 318 & 14 & 14 & 0 & 373\\
$90^\circ$ & 9 & 31 & 53 & 6 & 4 & 103\\
$135^\circ$ & 6 & 47 & 13 & 84 & 1 & 151\\
$180^\circ$ & 2 & 1 & 3 & 2 & 14 & 22\\
\midrule
$n_e(Z)$ & 358 & 423 & 89 & 107 & 19 & 996\\
$\Delta n_e$ & $+11$ & $+50$ & $-14$ & $-44$ & $-3$ & 0\\
\bottomrule
\end{tabular}

\smallskip
\begin{minipage}{0.98\linewidth}\footnotesize
\textit{Notes:} Cross-checked against both \texttt{transitions.csv} and the frozen \texttt{v2} angle log ($141$ improved, $783$ unchanged, $72$ degraded; MCE drops from $50.60^\circ$ to $45.09^\circ$, $-5.51^\circ$). Predictions within $45^\circ$ rise from $720$ to $781$ ($+61$). Among items whose \texttt{Exact8} status did not change, \texttt{Orig} records $58$ wrong-to-right flips ($20$ from $90^\circ\!\to\!45^\circ$ and $38$ from $135^\circ\!\to\!45^\circ$) versus $20$ right-to-wrong flips ($9$ from $45^\circ\!\to\!90^\circ$, $10$ from $45^\circ\!\to\!135^\circ$, and $1$ within $45^\circ$).
\end{minipage}
\end{table}

\clearpage

\paragraph{Complete \texttt{Ctrl200}, shared-367, and DeepSeek retry credit checks.}
On \texttt{Ctrl200} (200 items, 187 clusters), $\Delta_{\mathrm{Orig}}(Z, R)$ equals $-0.50$\,pp ($[-3.03, 2.04]$, $p=1.0$) on DeepSeek, $+0.50$\,pp ($[-2.02, 3.03]$, $p=1.0$) on Flash, and $+1.50$\,pp ($[-1.53, 4.71]$, $p=0.5488$) on 7B. Restricting \texttt{Sel368} to DeepSeek's 367 complete items gives $+1.63$\,pp ($[-1.10, 4.38]$, $p=0.3269$) for Flash and $+4.09$\,pp ($[0.81, 7.38]$, raw $p=0.0237$) for 7B. On DeepSeek \texttt{Sel208}, 148 of 208 retries ($71.15\%$) fall at $45^\circ$, and \texttt{Orig} already credits 80 of those 148 retries.

\paragraph{Extended Qwen3.5-Flash full-panel parsing, fallback, and \texttt{Regime P} MCE details.}
Expanding Table~\ref{tab:flash_sens} across all 1,838 items (1,059 clusters; 1,831 queried Stage-2 pairs after 7 unqueried invalid $S_1$), strict JSON yields 1,600 valid $R\&Z$ pairs, 229 joint fallbacks to valid $S_1$ (\texttt{Regime P}), and 9 double-zero items (7 invalid $S_1$ plus 2 degenerate \texttt{P-RD}). Hit counts ($S_1 / R / Z$) after applying each rule are $1{,}312 / 1{,}344 / 1{,}359$ under \texttt{P}, $1{,}312 / 1{,}346 / 1{,}366$ under \texttt{I}, and $1{,}312 / 1{,}331 / 1{,}369$ under post-hoc single-JSON extraction (\texttt{SJ-P}, recovering 212 prose-wrapped pairs for 1,812 valid pairs). Relative to \texttt{P}, \texttt{SJ-P} adds $+10$ hits on $Z$ and loses $13$ hits on $R$. Corresponding net $Z - R$ answer gains are $+15 / +20 / +38$, and net $Z - S_1$ gains are $+47 / +54 / +57$. Uncorrected exact cluster sign-flip $p$-values are $0.0072 / 0.0045 / 0.1635$ for $R - S_1$ and $1.43\!\times\!10^{-4} / 2.26\!\times\!10^{-5} / 1.84\!\times\!10^{-5}$ for $Z - S_1$. Under \texttt{P}, all $+32$ net $R - S_1$ hits arise in \texttt{P-RD} ($+3.80$\,pp, $p=0.0016$; \texttt{C-OVO} $0$), while per-item overlaps show 70 of 97 crop-corrected items were also corrected by retrying and 18 of 50 crop-lost items were retained by retrying (32 uniquely correct in $S_1$). On the separate fixed-selection endpoints under post-hoc \texttt{SJ-P}, Flash \texttt{Sel368} \texttt{Orig} moves from $190$ to $203$ (W/L $24/11$, $+3.53$\,pp, raw $p=0.04684$, Holm $p=0.0468$) and \texttt{Sel208} \texttt{Exact8} moves from $28$ to $37$ (W/L $11/2$, $+4.33$\,pp, raw $p=0.02246$, Holm $p=0.0449$; verified against the frozen local verification log, while the public anonymized direction table stores strict-JSON directions). On \texttt{C-OVO}, Flash \texttt{Regime P} valid-direction \texttt{MCE} reductions are $+1.27^\circ$ on 990 valid items for \texttt{Full996} (versus $+1.55^\circ$ on 811 in \texttt{C}) and $+3.06^\circ$ on 206 valid items for \texttt{Sel208} (versus $+4.06^\circ$ on 155 in \texttt{C}).

\paragraph{Qwen3.5-Flash four-regime $G$ sensitivity and \texttt{P-RD} option structure.}
Across \texttt{P}/\texttt{C}/\texttt{I}/\texttt{M}, Flash's $G$ equals $+0.122/+0.150/+0.206/+0.533$\,pp on \texttt{Full996} and $-0.120/-0.161/+0.302/+0.433$\,pp on \texttt{Sel208}. Auditing all 842 \texttt{P-RD} items confirms 100\% adjacent-distractor exclusion with an image-free option-isolation baseline of $59.59\%$ ($61.00\%$ across all 1,838 items). Figure~\ref{fig:7b_transitions} visualizes the 25-cell transition matrix in Table~\ref{tab:app_7b_matrix} alongside the subset of transitions that flipped \texttt{Orig} answers with unchanged \texttt{Exact8}.

\begin{figure*}[ht]
\centering
\includegraphics[width=\textwidth]{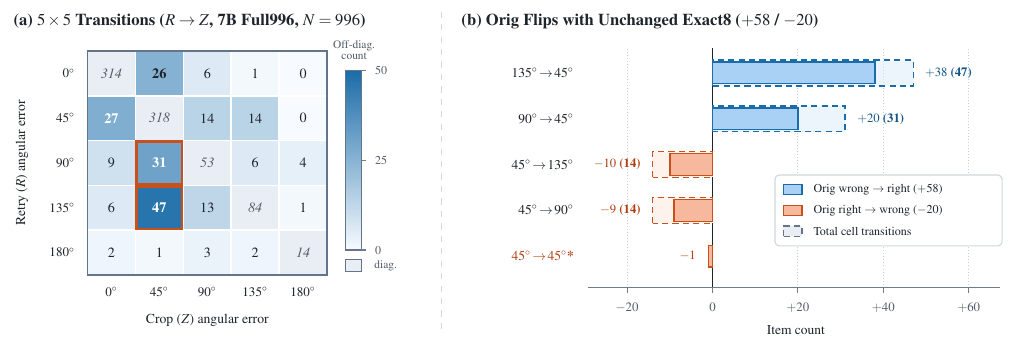}
\caption{Circular error transitions ($R \to Z$) on Qwen2.5-VL-7B \texttt{Full996} ($N=996$). (a) Off-diagonal-scaled $5\times 5$ transition heatmap matching all 25 counts in Table~\ref{tab:app_7b_matrix} (diagonal cells muted in gray; vermilion borders highlight the $90^\circ\!\to\!45^\circ$ and $135^\circ\!\to\!45^\circ$ cells). (b) Items whose \texttt{Orig} score flipped while \texttt{Exact8} stayed unchanged ($+58$ wrong-to-right vs.\ $-20$ right-to-wrong; dashed bars mark total cell transitions, separating the 31 and 47 moves from the 20 and 38 \texttt{Orig} wins). The asterisk on $45^\circ\!\to\!45^\circ{}^*$ denotes the diagonal cell (318 total items, dashed bar omitted) containing 1 \texttt{Orig} flip (anonymized item \texttt{covo\_0839}: ground truth $4$, ordered options $[2, 7, 1, 4]$, $R=5$, $Z=3$, so both arms err by $45^\circ$ yet \texttt{Orig} credits $R$ and penalizes $Z$ under asymmetric options and frozen tie order).}
\label{fig:7b_transitions}
\end{figure*}

\clearpage
\section{Budgeted Selection Curves, OOF Replay, and Component Timings}
\label{app:budget}

Tables~\ref{tab:policy} and \ref{tab:app_curves} and Figure~\ref{fig:budget_latency} report the exploratory 20\% policy comparison, full $0\%$--$100\%$ budget sweep, five-fold out-of-fold quantile replay, and batch-1 A100 component timings on Qwen2.5-VL-7B (\texttt{v2}). For valid anchor boxes ($A = \mathrm{area}/10^6$; invalid boxes score $-999$; ties broken by ascending item ID), the \texttt{Geometry} rule is piecewise: $-A$ on \texttt{C-OVO} (max $|\mathrm{score} + A| = 0$ across all 996 items) and $-(A + 0.1m)$ on \texttt{P-RD}, where $m$ is the top-1 minus top-2 normalized dot-product gap over all eight egocentric directions (distinct from the candidate-based historical selector margin in Appendix~\ref{app:data}). Switching from \texttt{Area} (193 \texttt{C-OVO}, 175 \texttt{P-RD}, 1,050 hits) to \texttt{Geometry} (217 \texttt{C-OVO}, 151 \texttt{P-RD}, 1,057 hits) shifts the cross-task budget allocation without a statistically significant gain ($+0.38$\,pp, $p=0.0654$). In Table~\ref{tab:app_curves}, the \texttt{Margin} column denotes the separate eight-label log-probability top-1 minus top-2 margin.

\begin{table}[ht]
\caption{Exploratory Qwen2.5-VL-7B (\texttt{v2}) policy replay on 1,838 items (1,059 image clusters). $K$ counts second-pass calls; unselected items retain $S_1$. Estimated latency sums batch-1 A100 component means by call rate.}
\label{tab:policy}
\centering\small
\setlength{\tabcolsep}{4pt}
\begin{tabular}{lrrrrr}
\toprule
Policy & $K$ & Hits & MCQ (\%) & $\Delta$ vs.\ $S_1$ (pp) & Est.\ ms\\
\midrule
Keep $S_1$ & 0 & 1035 & 56.31 & $+0.00$ & 2,286\\
Always $R$ & 1838 & 965 & 52.50 & $-3.81$ & 2,853\\
Always $Z$ & 1838 & 1026 & 55.82 & $-0.49$ & 2,870\\
Geometry (20\%) & 368 & 1057 & 57.51 & $+1.20$ & 2,403\\
Area (20\%) & 368 & 1050 & 57.13 & $+0.82$ & 2,403\\
Entropy (20\%) & 368 & 1045 & 56.86 & $+0.54$ & 3,450\\
Frozen \texttt{structure368} & 368 & 1021 & 55.55 & $-0.76$ & 2,403\\
\bottomrule
\end{tabular}

\smallskip
\begin{minipage}{0.98\linewidth}\footnotesize
\textit{Notes:} Fixed $K=368$ equalizes extra model calls, not total compute. For valid anchor boxes ($A = \mathrm{area}/10^6$; invalid boxes score $-999$; ties broken by ascending item ID), \texttt{Geometry} uses a piecewise score: $-A$ on \texttt{C-OVO} and $-(A + 0.1m)$ on \texttt{P-RD}, where $m$ is the top-1 minus top-2 normalized dot-product gap over all eight egocentric directions (distinct from the candidate-based historical selector margin and from log-probability \texttt{Margin} in Table~\ref{tab:app_curves}). Moving from \texttt{Area} (193 \texttt{C-OVO} / 175 \texttt{P-RD}, 1,050 hits) to \texttt{Geometry} (217 \texttt{C-OVO} / 151 \texttt{P-RD}, 1,057 hits; 342/368 overlap) shifts task allocation without a significant gain over \texttt{Area} ($+0.38$\,pp, $p=0.0654$) or \texttt{Entropy} ($+0.65$\,pp, $p=0.3112$). Five-fold image-grouped out-of-fold unlabeled quantile thresholds reproduce 1,057 / 1,051 / 1,045 hits ($K=368 / 372 / 364$) for this model, sample, and 20\% threshold. Estimated \texttt{Entropy} latency reflects the uncached \texttt{v1} eight-label forward pass ($1{,}047.89$\,ms) without KV-cache reuse.
\end{minipage}
\end{table}

\begin{figure*}[ht]
\centering
\includegraphics[width=\textwidth]{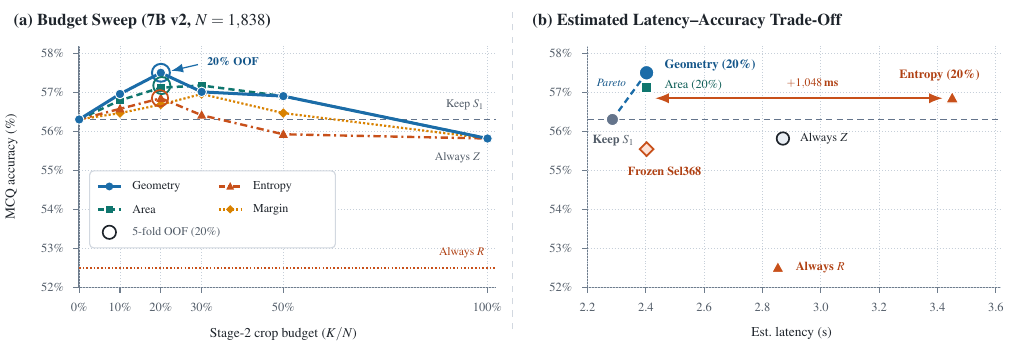}
\caption{Exploratory budget--accuracy and latency trade-offs on Qwen2.5-VL-7B (\texttt{v2}, $N=1{,}838$). (a) Stage-2 crop budget sweep ($0\%$--$100\%$) for \texttt{Geometry}, \texttt{Area}, \texttt{Entropy}, and log-probability \texttt{Margin} against Keep $S_1$ ($56.31\%$), Always $Z$ ($55.82\%$), and Always $R$ ($52.50\%$), with 5-fold out-of-fold 20\% replay rings (\texttt{Geometry} $57.51\%$, \texttt{Area} $57.18\%$, \texttt{Entropy} $56.86\%$). (b) Component-summed estimated latency versus MCQ accuracy: \texttt{Geometry} (20\%) lies on the accuracy--latency frontier ($2.40$\,s, $57.51\%$), whereas \texttt{Entropy} (20\%) incurs $+1{,}048$\,ms of uncached forward-pass overhead ($3.45$\,s) and transferring the frozen DeepSeek selection (\texttt{Sel368}) degrades accuracy to $55.55\%$ ($-0.76$\,pp vs.\ $S_1$).}
\label{fig:budget_latency}
\end{figure*}

\begin{table}[ht]
\caption{Full exploratory budget sweep on Qwen2.5-VL-7B (\texttt{v2}, $N=1{,}838$; hits out of 1,838) and measured batch-1 A100 component timings ($n=100$, 10 warmups). \texttt{Margin} denotes the eight-label log-probability top-1 minus top-2 margin.}
\label{tab:app_curves}
\centering\small
\setlength{\tabcolsep}{4pt}
\begin{tabular}{rrrrrr|lrrr}
\toprule
Budget (\%) & $K$ & Geometry & Area & Entropy & Margin & Component & Mean (ms) & p50 (ms) & p95 (ms)\\
\midrule
0\%   & 0     & 1,035 & 1,035 & 1,035 & 1,035 & \texttt{s1\_gen} & 2,285.51 & 2,241.75 & 3,291.75\\
10\%  & 184   & 1,047 & 1,044 & 1,040 & 1,038 & \texttt{struct\_router\_cpu} & 0.015 & 0.018 & 0.024\\
20\%  & 368   & 1,057 & 1,050 & 1,045 & 1,042 & \texttt{geo\_solver\_cpu} & 0.015 & 0.015 & 0.019\\
30\%  & 551   & 1,048 & 1,051 & 1,037 & 1,047 & \texttt{r\_prep\_cpu} & 5.00 & 5.12 & 6.27\\
50\%  & 919   & 1,046 & 1,046 & 1,028 & 1,038 & \texttt{s2\_r\_gen} & 562.24 & 564.61 & 671.00\\
100\% & 1,838 & 1,026 & 1,026 & 1,026 & 1,026 & \texttt{z\_prep\_cpu} & 13.97 & 14.31 & 18.74\\
\multicolumn{6}{c|}{5-fold OOF 20\% replay: Geom 1,057 ($K{=}368$);} & \texttt{s2\_z\_gen} & 570.55 & 577.60 & 692.03\\
\multicolumn{6}{c|}{Area 1,051 ($K{=}372$); Entropy 1,045 ($K{=}364$).} & \texttt{v1\_entropy\_fwd} & 1,047.89 & --- & ---\\
\bottomrule
\end{tabular}

\smallskip
\begin{minipage}{0.98\linewidth}\footnotesize
\textit{Notes:} Estimated policy latencies sum component means by call rate $r = K/N$: Keep $S_1 = 2{,}285.52$\,ms; Always $R = 2{,}852.76$\,ms; Always $Z = 2{,}870.05$\,ms (measured \texttt{routed\_z\_e2e} $= 2{,}870.07$\,ms); Geometry/Area 20\% $= 2{,}402.57$\,ms; Entropy 20\% $= 3{,}450.45$\,ms. Peak GPU memory allocated: $15.65$\,GiB.
\end{minipage}
\end{table}

\clearpage
\section{Supporting Confounder Controls}
\label{app:controls}

To bound alternative explanations without mixing external tasks or cross-model attributions into our main two-task panel, Table~\ref{tab:app_controls} summarizes four supporting controls, each labeled with its exact model, sample composition, and denominator:
\begin{enumerate}
\item \textbf{Cross-benchmark 3D control (\texttt{P0-A}, CV-Bench 3D \citep{tong2024cambrian}):} On 300 items (240 image clusters), cropping shows little evidence of improvement over full-image retries on \textbf{Qwen3.5-Flash} ($N=300$: $282 \to 284$, $+0.67$\,pp, $[-1.22, 2.61]$, $p=0.7266$; Top-60 full-pool policy at $N=300$: $282 \to 283$, $+0.33$\,pp, $p=1.0$; restricted to the $n=60$ selected items alone: $49 \to 50$, $+1.67$\,pp) or on \textbf{Qwen2.5-VL-7B (\texttt{v1})} using dataset native boxes ($N=300$: $219 \to 222$, $+1.00$\,pp, $p=0.772$; small-object $n=60$ subset: $-13.33$\,pp, $p=0.0768$). DeepSeek-V4.1-Flash was not evaluated on CV-Bench 3D.
\item \textbf{Output-budget truncation control (\texttt{P0-B}, Qwen3.5-Flash):} Motivated by evidence that output-budget regimes alter measured gaps in multilingual reasoning \citep{goyalCap2026}, we tested truncation directly on our spatial slice. On 79 historically truncated items (66 clusters), doubling the completion token cap from 4,096 to 8,192 raised valid final-line outputs from 39 to 61, Python-consistent answers from 37 to 59 ($+27.85$\,pp, $[14.13, 41.33]$, $p=3.88\times 10^{-4}$), and ground-truth accuracy from 26 to 34 ($+10.13$\,pp, $[0.00, 20.48]$, $p=0.0963$).
\item \textbf{Full-panel routing ablation (\texttt{B1}, DeepSeek-V4.1-Flash):} Evaluated on the full 1,838-item denominator by merging 110 freshly queried policy-disagreement contrast items (92 \texttt{C-OVO}, 18 \texttt{P-RD}; 220 fresh calls) with historical outputs, learned utility routing shows no significant advantage over the simple structure rule ($-0.16$\,pp, $p=0.6636$) or cheap rule ($+0.16$\,pp, $p=0.7011$; all Holm $p \ge 0.98$).
\item \textbf{$2\times 2$ Stage-2 prompt factorial (\texttt{B3}, DeepSeek-V4.1-Flash, exploratory):} Analogous to factorial intervention diagnostics used for multi-image schema bottlenecks \citep{xuSchema2026}, we ran a $2\times 2$ prompt ablation on 100 items (97 clusters; 400 calls). Requesting intermediate \texttt{visible\_cues} text inflated mean completion tokens by $3.73\times$ with a $-0.50$\,pp main effect ($p=1.0$; two-pair item-contrast numerators $\times 2$: six $+1$, three $-1$, two $-2$, giving $-0.5$ net hits), while restoring \texttt{question\_context} shifted accuracy by $+3.50$\,pp ($p=0.0918$; interaction $-3.00$\,pp, $p=0.5078$). Because \texttt{B3} ran solely on DeepSeek, it is not extrapolated to Qwen2.5-VL-7B.
\end{enumerate}

\begin{table*}[ht]
\caption{Summary of supporting confounder controls, with exact model attribution, sample denominators, contrast details, and two-sided exact image-cluster sign-flip $p$-values.}
\label{tab:app_controls}
\centering\scriptsize
\setlength{\tabcolsep}{3.5pt}
\begin{tabular}{llllrrl}
\toprule
Control & Model & Scope & $N$ / Clusters & Count / Contrast Detail & $\Delta$ (pp) & Exact $p$\\
\midrule
\texttt{P0-A} & Qwen3.5-Flash & CV-Bench 3D ($Z-R$, full) & 300 / 240 & $282 \to 284$ (6\,W / 4\,L) & $+0.67$ & 0.7266\\
\texttt{P0-A} & Qwen3.5-Flash & CV-Bench 3D (Top-60 policy, full) & 300 / 240 & $282 \to 283$ (sel60: $49\to 50$) & $+0.33$ & 1.0000\\
\texttt{P0-A} & Qwen2.5-VL-7B (\texttt{v1}) & CV-Bench 3D ($Z-R$, native boxes) & 300 / 240 & $219 \to 222$ (small-60: $-13.33$\,pp) & $+1.00$ & 0.772\\
\texttt{P0-B} & Qwen3.5-Flash & Truncation 4k$\to$8k (Python match) & 79 / 66 & $37 \to 59$ (28\,W / 6\,L) & $+27.85$ & $3.88\times 10^{-4}$\\
\texttt{P0-B} & Qwen3.5-Flash & Truncation 4k$\to$8k (Ground truth) & 79 / 66 & $26 \to 34$ (13\,W / 5\,L) & $+10.13$ & 0.0963\\
\texttt{B1}   & DeepSeek-V4.1-Flash & Learned vs.\ Structure (110 fresh + hist.) & 1,838 / 1,059 & 9\,W / 12\,L & $-0.16$ & 0.6636\\
\texttt{B3}   & DeepSeek-V4.1-Flash & \texttt{visible\_cues} main effect ($3.73\times$ tok.) & 100 / 97 & 6 pos.\ / 5 neg.\ (weighted$^*$) & $-0.50$ & 1.0000\\
\texttt{B3}   & DeepSeek-V4.1-Flash & \texttt{question\_context} main effect & 100 / 97 & 8 pos.\ / 2 neg.\ (weighted$^*$) & $+3.50$ & 0.0918\\
\bottomrule
\end{tabular}

\smallskip
\begin{minipage}{0.98\linewidth}\footnotesize
\textit{Notes:} All $p$-values use exact two-sided image-cluster sign-flip tests. $^*$For \texttt{B3}'s $2\times 2$ factorial, each item's main-effect contrast averages two pairs (multiplied by 2 into exact integers for cluster DP): for \texttt{visible\_cues}, six items equal $+1$, three equal $-1$, and two equal $-2$ (89 equal $0$), giving sum $-1$ and net effect $-1/(2\times 100) = -0.50$\,pp; for \texttt{question\_context}, item contrasts sum to $+7$ ($+7/200 = +3.50$\,pp).
\end{minipage}
\end{table*}

\clearpage
\section{Reproducibility Checklist, Verification Audit, and Licensing}
\label{app:repro}

\paragraph{Independent dual-path verification and table accounting.}
Core frozen datasets and derived aggregates were verified through independent, zero-shared-import re-computation pipelines and unit/fault-injection test suites on frozen caches (referenced below by anonymous artifact identifiers rather than repository commit hashes):
\begin{itemize}
\item \textbf{Cloud paired baseline (\texttt{Freeze A}):} 18/18 raw input SHA-256 checksums unchanged; 82,407 scored cells across 2,995 samples matched with 0 differences; 14/14 unit and fault-injection tests passed; 11/11 deterministic artifacts reproduced byte-for-byte in a clean directory.
\item \textbf{Open-weight \texttt{v2} replication (\texttt{Freeze B}):} 33,084 scored cells matched with 0 differences; all 3,676 Stage-2 JPEG hashes rebuilt with 100\% agreement; 7B \texttt{H2} 95\% bootstrap interval $[-4.81, 1.92]$\,pp independently confirmed by exact integer convolution; 32/32 deterministic string re-runs passed.
\item \textbf{Three-model \texttt{C-OVO} scoring audit (\texttt{Freeze C}, locked \texttt{Protocol C}):} 2,300 item rows matched with 0 discrete differences and maximum floating-point discrepancy $8.88\times 10^{-16}$; 14/14 frozen reconciliation anchors matched; 12/12 unit and fault-injection tests passed; 10/10 output files reproduced byte-for-byte in a clean directory.
\item \textbf{Manuscript table accounting (15 tables total):} Eleven tables are generated programmatically and checked byte-for-byte by our verification script (\texttt{--check}): Main Tables~\ref{tab:fixed}, \ref{tab:flash_sens}, \ref{tab:scoring}, and \ref{tab:same_item}, plus Appendix Tables~\ref{tab:bridge}, \ref{tab:app_decomp}, \ref{tab:app_ranking}, \ref{tab:app_contrasts}, \ref{tab:app_7b_matrix}, \ref{tab:policy}, and \ref{tab:app_retry_std}. The remaining four appendix tables are maintained inline and cross-checked manually against frozen logs and scripts: Table~\ref{tab:app_configs} (runner scripts and cache metadata), Table~\ref{tab:app_weights} (rational weights also algebraically asserted by the script), Table~\ref{tab:app_curves} (budget CSV and timing logs), and Table~\ref{tab:app_controls} (supporting-control verification logs and per-item CSVs).
\end{itemize}

\paragraph{Standalone anonymized supplemental package.}
The accompanying anonymized supplemental archive (\texttt{anonymized\_supplement.zip}) provides a stdlib-only Python~3 entry point (\texttt{python3 -IBS verify\_tables.py --check}) requiring no GPU, network access, API keys, raw images, or private paths, plus an optional NumPy script (\texttt{verify\_bootstrap\_numpy.py}). Tested in an isolated temporary directory, verification explicitly separates three tiers using runtime checks immune to Python's \texttt{-O} mode:
\begin{enumerate}
\item \textbf{Per-item exact recomputation (stdlib):} Reads \texttt{data/covo996\_anonymized\_directions.csv} (996 anonymized integer rows with verified unique item and cluster IDs, 208/100/688 strata, $0$--$7$ bounds, and missingness checks) and \texttt{data/two\_task1838\_anonymized\_hits.csv} (1,838 anonymized two-task binary hit/validity records across 1,059 sequential cluster IDs) to independently recompute the 996/996 adjacent-exclusion audit ($\chi^2_9 = 8.3373$, blind $62.20\%$), 450 \texttt{P/C/I} arm sums, 20 $R\!\to\!Z$ matrices, exact $\times 140$ cluster sign-flip DP and Holm $p$-values for \texttt{Family V} and \texttt{Family W1-H}, DeepSeek's $18/25$ ($80/148$) \texttt{Orig} breakdown, 7B \texttt{Full996} hits ($672/618/667$ vs.\ $385/347/358$), unrounded $T_1(Z, S_1) = 800/208 = +3.85$\,pp, \texttt{covo\_0839}, MCE valid-denominator scaling ($811/990$, $155/206$), exact rational Appendix~\ref{app:retry_std} standardized point estimates, all 25 cells of Table~\ref{tab:app_7b_matrix}, and all two-task Flash/7B full-panel counts and overlaps ($70/97$, $50 = 18 + 32$, $1{,}782$ scoreable).
\item \textbf{Per-item bootstrap recomputation (optional NumPy):} \texttt{verify\_bootstrap\_numpy.py} independently reproduces all six Figure~\ref{fig:comparator}a cluster-bootstrap 95\% CIs (12 endpoints, 10,000 draws, seed 42) directly from \texttt{two\_task1838\_anonymized\_hits.csv} and all Appendix~\ref{app:retry_std} paired cluster-bootstrap 95\% CIs (10,000 draws, seed 42) directly from \texttt{covo996\_anonymized\_directions.csv}.
\item \textbf{Frozen-reference input consistency and aggregated tables (stdlib):} Independently verifies exact \texttt{U35}/\texttt{U10} rational weights, paired $\times 140$ support, the $41/140$ worked example, exact convolution CI for 7B \texttt{H2}, exact UTF-8 SHA-256 digests for all six normalized prompt templates in \texttt{data/prompts\_exact.json}, all 6 point estimates and 12 interval endpoints in \texttt{data/figure1\_ci.csv} against independently reproduced frozen references, all six exact ties in Table~\ref{tab:app_ranking}, and raw-byte reproduction (\texttt{read\_bytes}) of all eleven script-generated LaTeX tables (DeepSeek \texttt{P-RD}, 7B policy/latency replays, and \texttt{P-RD} box geometry remain at the aggregated-summary tier).
\end{enumerate}
Private caches, raw model texts, MS-COCO filenames, API credentials, internal workflow logs, local paths, commit hashes, and author identifiers are excluded from the archive.

\paragraph{Upstream dataset licensing.}
ViewSpatial-Bench questions and annotations \citep{li2025} remain governed by their upstream benchmark release terms. MS-COCO \texttt{val2017} annotations are licensed under CC-BY 4.0, while the underlying MS-COCO photographs remain governed by their respective Flickr Terms of Use \citep{lin2014coco}; no raw MS-COCO photographs are redistributed in this manuscript or its supplemental archive.

\clearpage
\section{Sensitivity to Retry Error Distributions}
\label{app:retry_std}

\paragraph{Motivation and research question.}
Section~\ref{sec:scoring} documents opposite signs of $G$ on \texttt{Sel208} for DeepSeek ($-2.157$\,pp) and Qwen2.5-VL-7B ($+3.444$\,pp; locked contrast \texttt{W1-H2} $= -5.601$\,pp, Holm $p = 5.28\times 10^{-5}$). Although both models are evaluated on identical items and achieve exactly 26 \texttt{Exact8} hits on the full-image retry $R$, their non-exact retry error compositions differ sharply: DeepSeek places 148 retries at $45^\circ$ and 34 at $\ge 90^\circ$ ($20$ at $90^\circ$, $11$ at $135^\circ$, $3$ at $180^\circ$), whereas 7B places 86 at $45^\circ$ and 96 at $\ge 90^\circ$ ($27$, $62$, $7$). On the strict three-model complete-case intersection ($N=155$), $45^\circ$ retry counts remain 113 for DeepSeek, 110 for Flash, and 67 for 7B ($0^\circ$: 20, 23, 19; $\ge 90^\circ$: 22, 22, 69). This manuscript-review-stage exploratory sensitivity analysis asks how much cross-model $G$ contrasts shift under a common retry-error distribution.

\paragraph{Standardization design and bootstrap inference.}
From the anonymized 996-row \texttt{C-OVO} table, each item's per-item $G$ contribution (pp) for model $m$ is $g_{i,m} = 100\,[h(e_{i,m}(Z)) - h(e_{i,m}(R))]$, with $140\,h = (0, +38, -3, 0, 0)$ across $0^\circ$--$180^\circ$. We partition items by each model's retry error $e_{i,m}(R)$ into a primary \textbf{three-bin} coarsening $\{0^\circ, 45^\circ, \ge 90^\circ\}$ and a finer \textbf{five-bin} check $\{0^\circ, 45^\circ, 90^\circ, 135^\circ, 180^\circ\}$. Within each bin $k$, we compute model $m$'s empirical conditional mean $\bar{g}_{m,k}$ and reweight by the equal-weight average of the compared models' empirical retry-error frequencies, $w_k = \frac{1}{M}\sum_{m=1}^{M} \hat{p}_{m,k}$ (exact rational weights $(1/8, 9/16, 5/16)$ for 3-bin \texttt{Sel208}, and $(62/465, 290/465, 113/465)$ for 3-bin Strict-3). Because every \texttt{C-OVO} item is a distinct physical image cluster, exploratory 95\% percentile intervals use 10,000 paired cluster bootstrap draws (seed 42), re-estimating both pooled weights $w_k$ and conditional means $\bar{g}_{m,k}$ in every resample.

\begin{table*}[ht]
\caption{Review-stage exploratory sensitivity of $G$ (pp) to full-image retry ($R$) error-distribution standardization on \texttt{Sel208} ($N=208$) and the strict three-model complete-case intersection ($N=155$). Target weights equal the unweighted average of empirical $R$-error frequencies across the models in each row.}
\label{tab:app_retry_std}
\centering\scriptsize
\setlength{\tabcolsep}{3.4pt}
\begin{tabular}{llrrrrl}
\toprule
Panel \& Weighting & $N$ & DeepSeek $G$ & Flash $G$ & 7B $G$ & DeepSeek $-$ 7B & 95\% CI (DeepSeek $-$ 7B)\\
\midrule
\texttt{Sel208} observed (locked \texttt{W1-H2}) & 208 & $-2.157$ & --- & $+3.444$ & $-5.601$ & $[-8.032, -3.201]$ (locked)\\
\texttt{Sel208} 3-bin pooled ($0^\circ, 45^\circ, \ge 90^\circ$) & 208 & $-0.033$ & --- & $+1.853$ & $-1.885$ & $[-4.077, +0.311]$ (expl.)\\
\texttt{Sel208} 5-bin pooled ($0^\circ$--$180^\circ$, sparse) & 208 & $+0.321$ & --- & $+1.937$ & $-1.616$ & point est.\ only ($n_{180}{=}3$)\\
\midrule
Strict-3 observed (\texttt{Regime C}) & 155 & $-1.682$ & $-0.161$ & $+3.760$ & $-5.442$ & $[-8.327, -2.585]$ (Table~\ref{tab:app_contrasts})\\
Strict-3 3-bin pooled (3-model avg.) & 155 & $-0.062$ & $+0.921$ & $+1.415$ & $-1.478$ & $[-3.796, +0.922]$ (expl.)\\
\bottomrule
\end{tabular}

\smallskip
\begin{minipage}{0.98\linewidth}\footnotesize
\textit{Notes:} On \texttt{Sel208}, raw $R$-error counts $(0^\circ, 45^\circ, 90^\circ, 135^\circ, 180^\circ)$ are $(26, 148, 20, 11, 3)$ for DeepSeek and $(26, 86, 27, 62, 7)$ for 7B, giving 3-bin target weights $(26/208, 117/208, 65/208) = (1/8, 9/16, 5/16)$. On Strict-3 ($N=155$), 3-bin counts are $(20, 113, 22)$ for DeepSeek, $(23, 110, 22)$ for Flash, and $(19, 67, 69)$ for 7B, giving 3-model pooled weights $(62/465, 290/465, 113/465)$; standardized Flash$-$7B is $-0.494$\,pp ($[-2.684, +1.646]$) and DeepSeek$-$Flash is $-0.984$\,pp ($[-3.707, +1.758]$). Exploratory CIs use 10,000 paired image-cluster bootstrap draws (seed 42), re-estimating target weights and conditional bin means in each resample ($0$ unestimable draws in 3-bin; $484$ in 5-bin due to $n=3$ at $180^\circ$). Because $R$ is a model output, conditioning alters the estimand and does not replace locked \texttt{Family W1-H} tests or quantify a causal share of selection bias.
\end{minipage}
\end{table*}

\paragraph{Findings and sparse-bin limitations.}
Table~\ref{tab:app_retry_std} aligns standardized contrasts with the locked comparisons. Under three-bin common weights on \texttt{Sel208}, DeepSeek moves from $-2.157$ to $-0.033$\,pp and 7B from $+3.444$ to $+1.853$\,pp, narrowing DeepSeek$-$7B from $-5.601$ to $-1.885$\,pp (95\% CI $[-4.077, +0.311]$, 0 unestimable resamples). Under five-bin common weights, DeepSeek shifts slightly positive ($+0.321$\,pp) and 7B is $+1.937$\,pp (difference $-1.616$\,pp); because DeepSeek has only $n=3$ retries at $180^\circ$, 484 of 10,000 resamples hit an empty stratum, so five-bin values serve as sparse point-estimate checks only. On Strict-3 ($N=155$, 0 unestimable resamples), standardized $G$ equals $-0.062$\,pp (DeepSeek), $+0.921$\,pp (Flash), and $+1.415$\,pp (7B), with all pairwise 95\% CIs spanning zero (DeepSeek$-$7B: $-1.478$\,pp $[-3.796, +0.922]$; Flash$-$7B: $-0.494$\,pp $[-2.684, +1.646]$; DeepSeek$-$Flash: $-0.984$\,pp $[-3.707, +1.758]$).

\paragraph{Epistemic tier and interpretive boundaries.}
This standardization is a \textbf{manuscript-review-stage exploratory sensitivity analysis} conducted offline on frozen predictions; it does not replace locked \texttt{Family W1-H} tests or Holm $p$-values. Because $R$ is a model output and binning uses ground-truth error, conditioning on $e_{i,m}(R)$ alters the estimand and combines baseline error composition with model-specific transitions. Accordingly, the narrower standardized contrast ($-1.885$ vs.\ $-5.601$\,pp) must \emph{not} be interpreted as a causal share or percentage of selection bias explained. Rather, the sensitivity of DeepSeek's sign and contrast magnitude to retry-error weighting confirms our core mechanism: scoring sensitivity depends jointly on error composition, error transitions, and distractor geometry, and does not imply a stable, inherent model-level sign for $G$.

\endgroup

\end{document}